%% file: main.tex
\documentclass[10pt,twocolumn,letterpaper]{article}

\usepackage[pagenumbers]{cvpr} 

\input{preamble}

\definecolor{cvprblue}{rgb}{0.21,0.49,0.74}
\usepackage[pagebackref,breaklinks,colorlinks,allcolors=cvprblue]{hyperref}

\def\confName{CVPR}
\def\confYear{2027}

\title{VSurf: Feed-forward Visual Surface Learning with Structured Scene States}

\author{Zipeng Wang$^{1}$ \qquad Zehao Wu$^{2}$ \qquad Dan Xu$^{1}$\\
$^{1}$The Hong Kong University of Science and Technology \qquad $^{2}$Nanjing University\\
{\tt\small zwang253@cse.ust.hk \qquad zehaowu@smail.nju.edu.cn \qquad danxu@cse.ust.hk}
}

\makeatletter
\g@addto@macro\@maketitle{%
\begin{minipage}{\textwidth}
    \centering
    \includegraphics[width=1.0\textwidth]{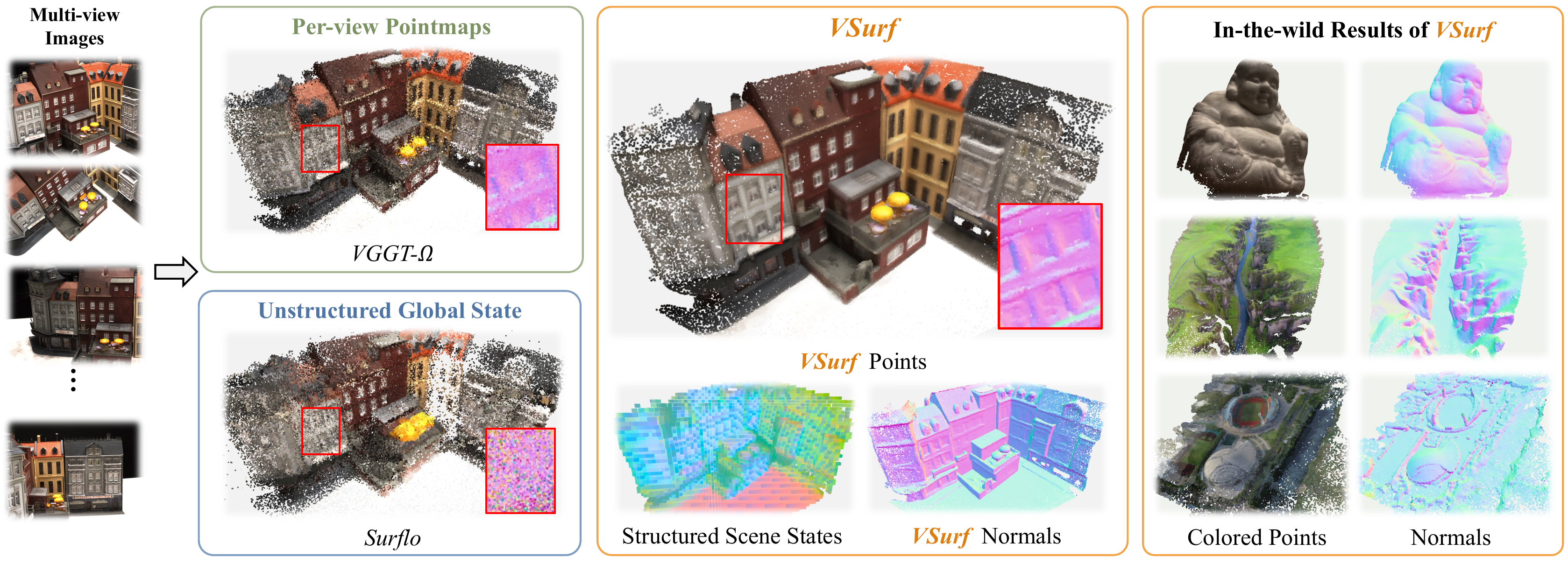}
    \captionof{figure}{\textbf{Feed-forward surface reconstruction with VSurf.} Given unposed multi-view images, existing per-view geometry models produce redundant and inconsistent pointmaps, while unstructured global representations struggle to preserve fine-grained geometric details. In contrast, VSurf consolidates multi-view geometry into spatially organized Structured Scene States, enabling coherent and detailed surface reconstruction. We further demonstrate its generalization to diverse in-the-wild scenes, with RGB-colored points and surface normals.}
    \label{fig:teaser}
\end{minipage}
    \par\vspace{12pt}
}
\makeatother

\begin{document}
\maketitle

\input{sec/0_abstract}    
\input{sec/1_introduction}
\begin{figure*}[!t]
    \centering
    \includegraphics[width=0.99\textwidth]{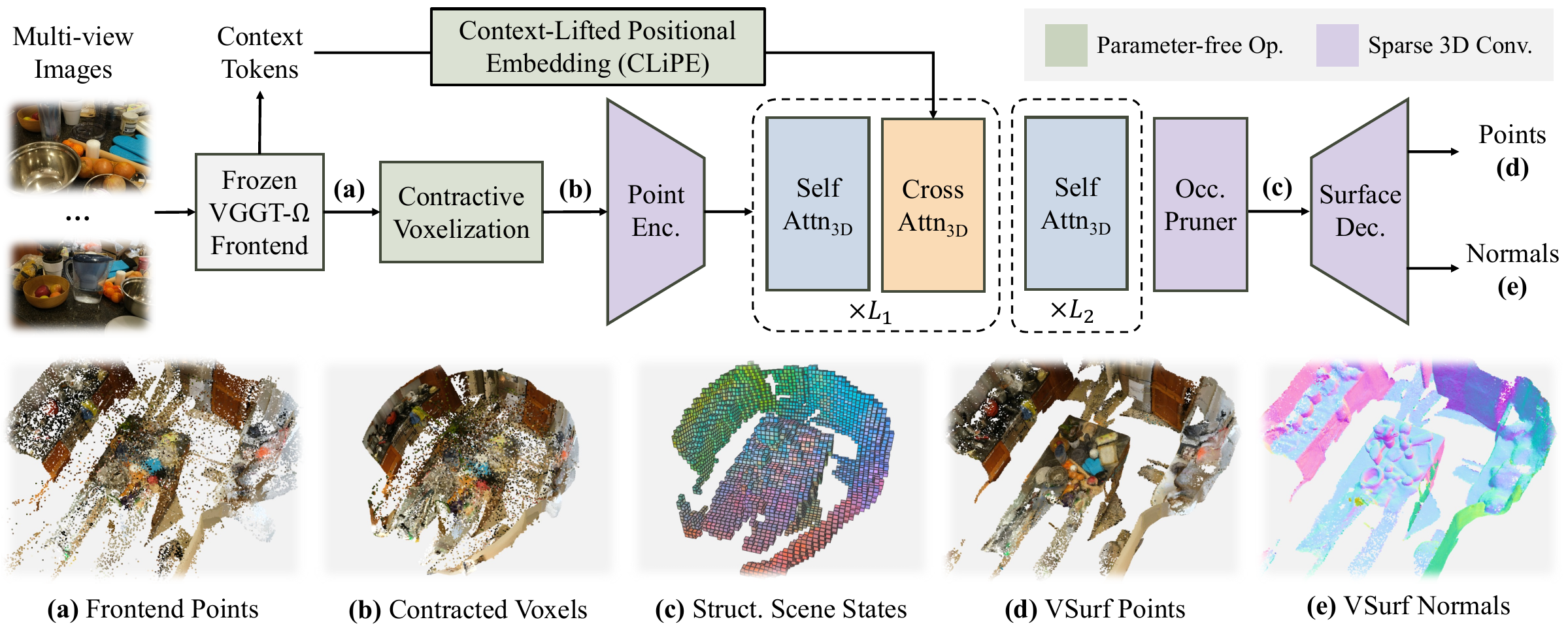}
    \caption{
    \textbf{Overview of VSurf.}
    A frozen geometry transformer extracts coarse pointmaps and context features from unposed multi-view images. Contractive voxelization and a sparse point encoder construct voxel features, which are consolidated through interleaved global voxel self-attention and voxel-to-context cross-attention. A parameter-free Context-Lifted Positional Embedding (CLiPE) incorporates 3D geometric priors into cross-attention. The refined features are pruned to form Structured Scene States, which are progressively decoded into surface-aligned oriented points. The bottom row illustrates the progression from noisy frontend predictions to coherent surface geometry.
    }
    \label{fig:framework}
\end{figure*}
\input{sec/2_related_works}
\input{sec/3_method}
\input{sec/4_experiment}

\input{sec/5_conclusion}
{
    \small
    \bibliographystyle{ieeenat_fullname}
    \bibliography{main}
}

\input{sec/X_suppl}
\clearpage
\end{document}

%% file: preamble.tex
\usepackage{multirow}

%% file: sec/0_abstract.tex
\begin{abstract}
	Recovering coherent 3D surfaces from multi-view images is a fundamental task in computer vision.
	Existing visual geometry transformers produce redundant and potentially inconsistent per-view pointmaps, while methods based on spatially unstructured global states struggle to preserve fine-grained geometric details.
	In this work, we introduce \textbf{VSurf}, a feed-forward framework that reconstructs coherent 3D surfaces from unposed multi-view images.
	VSurf consolidates noisy multi-view geometry predictions into Structured Scene States, a spatially organized sparse 3D representation that enables global geometric reasoning while preserving local surface details.
	Specifically, VSurf employs contractive voxelization to accommodate unbounded geometry, followed by a voxel transformer that interleaves global voxel self-attention with cross-attention to frontend context features.
	We further incorporate 3D geometric priors into cross-attention through a parameter-free positional embedding that lifts frontend context tokens into a shared 3D coordinate space.
	The resulting scene states are progressively upsampled through a sparse convolutional surface decoder to recover detailed, surface-aligned oriented points.
	Extensive experiments across diverse datasets demonstrate that VSurf achieves superior geometric accuracy and surface normal consistency over existing feed-forward methods, with consistent improvements across multiple geometry transformer frontends.
	Project page: \url{https://v-surf.github.io/}
\end{abstract}

%% file: sec/1_introduction.tex
\section{Introduction}

Reconstructing coherent 3D surfaces from multi-view images is a fundamental problem in computer vision. Traditional methods rely on per-scene optimization~\cite{schoenberger2016sfm,schoenberger2016mvs, wang2026hyrf, wang2021neus}, often requiring dedicated pipelines and substantial computation. 
Recent feed-forward methods~\cite{dust3r_cvpr24,yang2025fast3r,leroy2024mast3r}, particularly visual geometry transformers~\cite{wang2025vggt,wang2026vggtomega,depthanything3,wang2026pi3}, have significantly simplified this process by directly predicting dense 3D geometry from unposed images. However, their predictions remain pixel-aligned and view-indexed, resulting in redundant and inconsistent points across views that are difficult to fuse into a coherent surface.

To learn a single coherent surface, a natural alternative is to adopt a shared scene representation instead of per-view pointmaps. Recent approaches~\cite{ren2026tokengs,asim2026scenetok,chen2026nova3r,guedon2026surflo} have explored this direction by compressing multi-view observations into global latent tokens to reduce view-dependent redundancy. 
However, these methods employ a fixed number of latent tokens across scenes regardless of geometric complexity, which limits their capacity to preserve fine-grained surface details in complex scenes. 
Moreover, these representations lack explicit spatial organization, requiring additional mechanisms to establish spatial correspondence during decoding, as exemplified by the generative decoders in~\cite{guedon2026surflo,chen2026nova3r}.

Spatially structured scene representations offer a promising direction to address these limitations. 
Recent 3D generative models~\cite{ren2024xcube,xiang2025trellis,xiang2026trellis2} demonstrate the effectiveness of sparse voxel features for high-resolution geometry modeling. However, these methods primarily operate on explicit 3D assets with reliable surface information and well-defined boundaries, such as object meshes. Extending this paradigm to general scene reconstruction is non-trivial, as geometry transformers produce noisy, inconsistent, and potentially unbounded geometric predictions. 
The key challenge is to consolidate such imperfect observations into coherent surfaces without losing fine detail.

In this work, we introduce \textbf{VSurf}, a feed-forward framework that reconstructs coherent surface geometry from unposed multi-view images. Our core idea is to consolidate noisy and redundant per-view geometric predictions into \emph{Structured Scene States}, a spatially organized sparse 3D representation that supports global geometric reasoning while preserving local surface details.
Unlike per-view reconstruction methods, these states provide a shared geometric representation independent of individual image observations. Compared with spatially unstructured global representations, they explicitly associate learned geometric features with 3D locations, facilitating spatially grounded feature aggregation and detailed surface recovery.

Specifically, VSurf builds upon a frozen geometry transformer frontend that provides coarse pointmaps and geometric context features.
We first employ \emph{contractive voxelization} to map potentially unbounded geometry into a bounded domain for sparse voxelization.
A sparse convolutional encoder aggregates local observations, followed by a voxel transformer that interleaves global voxel self-attention with cross-attention to frontend context features.
To incorporate 3D geometric priors into context fusion, we introduce \emph{Context-Lifted Positional Embedding} (CLiPE), a parameter-free technique that lifts visual context tokens into a shared 3D coordinate space to enable spatially grounded context fusion.
The refined features are filtered by an occupancy predictor to form Structured Scene States, which are then progressively decoded into high-resolution, surface-aligned oriented points.
VSurf is trained with geometric supervision derived from posed RGB-D data without requiring high-quality scene-level meshes, and can be readily adapted to different geometry transformer frontends.

To summarize, our contributions are:
(1) We introduce \textbf{VSurf}, a feed-forward framework that consolidates noisy multi-view geometry into spatially organized Structured Scene States for coherent surface reconstruction.
(2) We develop a structured geometry consolidation strategy that integrates contractive voxelization, global voxel self-attention, and geometry-aware context fusion.
(3) Extensive experiments demonstrate that VSurf achieves superior geometric accuracy and surface normal consistency across diverse benchmarks, with consistent improvements using different geometry transformer frontends.

%% file: sec/2_related_works.tex
\section{Related Work}

\noindent{\textbf{Feed-forward 3D Reconstruction.}}
Recent feed-forward 3D reconstruction methods~\cite{fang2026dens3r,keetha2026mapanything,leroy2024mast3r,wang2025span3r,wang2025cut3r, wang2026flashvggt, wu2026point3r} have significantly simplified traditional multi-view reconstruction pipelines~\cite{schoenberger2016sfm,schoenberger2016mvs}.
DUSt3R~\cite{dust3r_cvpr24} directly predicts dense 3D pointmaps from image pairs without requiring known camera poses.
Subsequent methods, including Fast3R~\cite{yang2025fast3r}, VGGT~\cite{wang2025vggt}, $\pi^3$~\cite{wang2026pi3}, and Depth Anything 3 (DA3)~\cite{depthanything3}, extend this paradigm to multi-view reconstruction.
Despite their strong geometric reasoning capabilities, these methods produce pixel-aligned, per-view geometry predictions, resulting in redundant and inconsistent surface observations across views.
In contrast, VSurf consolidates these observations into a shared, spatially structured scene representation to recover coherent surface geometry.

\noindent{\textbf{Surface Reconstruction.}}
Recovering coherent 3D surfaces from images or point clouds has been extensively studied~\cite{curless1996tsdf,kazhdan2006poisson,kazhdan2013screenedpoisson,park2019deepsdf,mescheder2019occupancy,wang2021neus, wang2026hyrf}.
Recent approaches further explore generalizable feed-forward surface reconstruction.
IVGT~\cite{wu2026ivgt} learns an implicit neural scene representation from unposed multi-view images, enabling continuous SDF queries and surface extraction.
More closely related to our work, NOVA3R~\cite{chen2026nova3r} and Surflo~\cite{guedon2026surflo} compress multi-view observations into global latent states and employ flow-based decoders to generate surface points.
However, these methods employ a fixed number of latent tokens across scenes of varying geometric complexity, limiting their capacity to preserve fine-grained surface details.
Moreover, their lack of explicit 3D spatial organization makes direct structured decoding challenging, while their iterative flow-based decoders introduce additional inference overhead.
In contrast, VSurf learns a scene-adaptive set of spatially structured states, enabling global geometric reasoning and efficient, progressive surface decoding.

\noindent{\textbf{Structured 3D Scene Representations.}}
Spatially structured representations have been widely explored for scalable 3D geometry modeling.
Local Implicit Grids~\cite{jiang2020lig} and Convolutional Occupancy Networks~\cite{peng2020convonet} leverage spatially organized feature grids to represent complex shapes and scenes.
Recent sparse voxel-based methods, including SparseFlex~\cite{he2025sparseflex}, TRELLIS~\cite{xiang2025trellis}, and TRELLIS.2~\cite{xiang2026trellis2}, further demonstrate the effectiveness of structured representations for high-resolution geometry modeling.
However, these approaches primarily learn structured geometry from explicit 3D data, rather than noisy and potentially inconsistent multi-view predictions.
VSurf instead learns Structured Scene States directly from geometry transformer outputs, combining global voxel reasoning with spatially grounded visual context to recover coherent surface geometry.

%% file: sec/3_method.tex
\section{Method}
\label{sec:method}

Given $M$ unposed RGB images, \textbf{VSurf} reconstructs coherent 3D surfaces in a single feed-forward pass. As illustrated in Fig.~\ref{fig:framework}, a frozen geometry transformer provides coarse pointmaps and geometric context (Sec.~\ref{sec:coarse}). We organize these observations into voxel features and multiscale context tokens (Sec.~\ref{sec:encoding}), which are consolidated into \emph{Structured Scene States} through a voxel transformer with interleaved global voxel self-attention and voxel-to-context cross-attention (Sec.~\ref{sec:voxel_transformer}). A progressive surface decoder reconstructs high-resolution, surface-aligned oriented points from these states (Sec.~\ref{sec:decoder}). Training objectives and implementation details are provided in Sec.~\ref{sec:training}.

\subsection{Coarse Geometry from Frozen Frontend}
\label{sec:coarse}

We adopt VGGT-$\Omega$~\cite{wang2026vggtomega} as our frozen geometry transformer frontend. Given unposed multi-view images, the frontend estimates camera parameters and pixel-aligned depth maps. We obtain per-view pointmaps $\{P_m\}_{m=1}^{M}$ by unprojecting the predicted depths using the estimated camera parameters, where $P_m\in\mathbb{R}^{H\times W\times 3}$. Each 3D point is associated with its RGB color and a surface normal estimated from the predicted depth map. We additionally extract intermediate patch tokens to provide complementary geometric context. Our framework is also compatible with other visual geometry transformers~\cite{wang2026pi3,depthanything3,wang2025vggt,keetha2026mapanything} that provide pointmaps and intermediate patch tokens as context.

\subsection{Geometry and Context Encoding}
\label{sec:encoding}


We construct spatially organized voxel features from predicted pointmaps and multi-level context tokens from intermediate transformer layers of the frozen frontend, which provide complementary information for subsequent geometric consolidation.

\noindent\textbf{Contractive Voxelization.}
Uniform voxelization of predicted pointmaps is challenging for scenes with large or unbounded spatial extents. Moreover, geometric estimation errors in distant regions can cause substantial misalignment between predicted and ground-truth voxel supports. To address this, we employ \emph{Contractive Voxelization}, which maps unbounded geometry into a bounded domain before sparse voxel discretization. 
\begin{figure}[ht]
    \centering
    \includegraphics[width=\columnwidth]{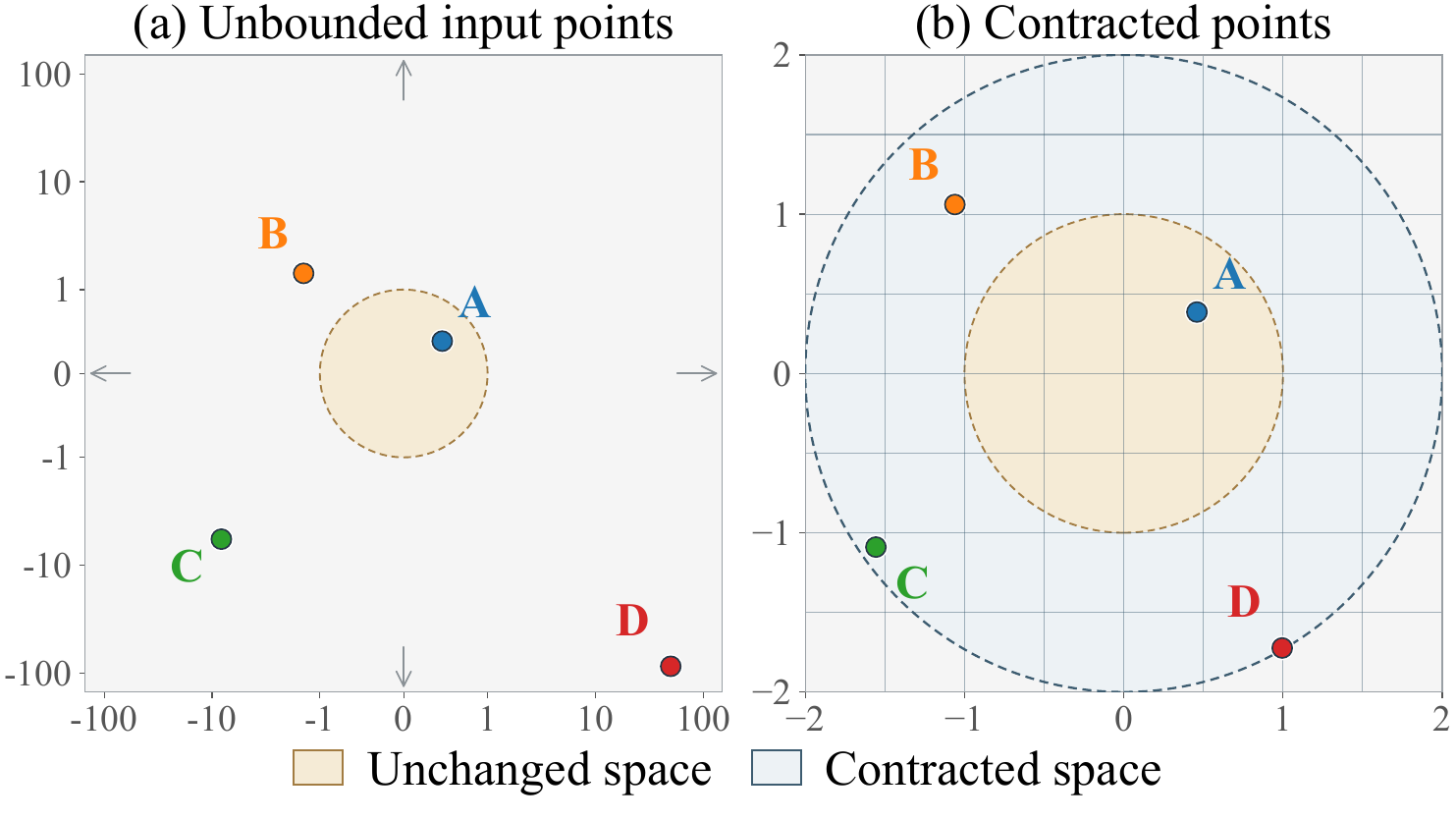}
    \caption{\textbf{Contractive voxelization of unbounded geometry.}
    (a) Four input points are displayed on symmetric logarithmic axes.
    (b) The same points after radial contraction on linear axes. 
    Points inside the yellow unit disk are unchanged, while points outside it are mapped into the blue annulus.}
    \label{fig:contraction}
\end{figure}
Specifically, we estimate a robust scene center $\boldsymbol{\mu}$ as the median of the predicted points and a scene scale $s$ as their median distance to $\boldsymbol{\mu}$. Each point $\mathbf{p}$ is normalized as $\mathbf{x}=(\mathbf{p}-\boldsymbol{\mu})/s$. Following \cite{barron2022mipnerf360}, we apply the nonlinear scene contraction:
\begin{equation}
f(\mathbf{x})=
\begin{cases}
\mathbf{x}, & \|\mathbf{x}\|_2\leq 1,\\[4pt]
\left(2-\dfrac{1}{\|\mathbf{x}\|_2}\right)
\dfrac{\mathbf{x}}{\|\mathbf{x}\|_2},
& \|\mathbf{x}\|_2>1.
\end{cases}
\label{eq:scene_contraction}
\end{equation}
As illustrated in Fig.~\ref{fig:contraction}, this mapping preserves the central region while progressively compressing distant geometry, reducing the sensitivity of voxel discretization to geometric errors and improving the alignment between predicted and ground-truth voxel supports. The contracted points are then discretized into a sparse voxel grid of resolution $R_{\mathrm{in}}^3$.

\noindent\textbf{Point Encoder.}
Given the contracted pointmaps, we aggregate points within each occupied voxel to construct initial voxel features. Specifically, we average their local offsets relative to the voxel center, surface normals, and RGB colors. These attributes are concatenated and linearly projected into $D_{\mathrm{in}}$-dimensional features. A hierarchical sparse 3D convolutional encoder further aggregates local geometry while progressively downsampling the grid to resolution $R_{\mathrm{neck}}^3$, producing voxel tokens $\mathbf{H}^{(0)}\in\mathbb{R}^{K\times D_{\mathrm{neck}}}$, where $K$ denotes the number of active voxels.

\noindent\textbf{Multi-level Context Tokens.}
To complement the voxelized geometry, we extract intermediate patch tokens from frontend layers $\{4,11,17,23\}$. These tokens are concatenated along the channel dimension and linearly projected to $D_{\mathrm{neck}}$, yielding geometric context tokens $\mathbf{T}\in\mathbb{R}^{J\times D_{\mathrm{neck}}}$.

\subsection{Voxel Transformer}
\label{sec:voxel_transformer}

\noindent\textbf{Architecture.}
We introduce a voxel transformer to consolidate noisy and redundant multi-view predictions into coherent, spatially organized scene features.
The transformer interleaves $L_1$ pairs of global voxel self-attention and voxel-to-context cross-attention, followed by $L_2$ additional global self-attention blocks for further refinement.
Global self-attention enables scene-wide geometric reasoning, while cross-attention incorporates complementary geometric information from the frontend context features.
After transformer refinement, a lightweight sparse convolutional occupancy predictor filters voxels unlikely to contain surfaces.
The retained voxel features and their spatial coordinates constitute the \emph{Structured Scene States}:
\begin{equation}
    \mathcal{S}=\{(\mathbf{c}_i,\mathbf{h}_i)\}_{i=1}^{K'},
    \label{eq:structured_states}
\end{equation}
where $\mathbf{c}_i$ and $\mathbf{h}_i$ denote the spatial coordinate and refined geometric feature of each retained voxel, respectively.

\noindent\textbf{Global Voxel Self-Attention.}
To capture scene-wide geometric relationships, we apply global self-attention over all active voxel tokens, allowing direct interactions between spatially distant regions.
Since each voxel token is associated with a 3D location in the contracted coordinate space, we incorporate its spatial position through 3D Rotary Positional Embeddings (3D RoPE)~\cite{yilmaz2026volt,yue2026litept}.
Specifically, we apply 3D RoPE to the attention queries and keys:
\begin{equation}
    \operatorname{Attn}_{\mathrm{3D}}(\mathbf{Q},\mathbf{K},\mathbf{V})
    =
    \operatorname{softmax}\!\left(
    \frac{
        \mathcal{R}(\mathbf{Q},\mathbf{X}_q)
        \mathcal{R}(\mathbf{K},\mathbf{X}_k)^\top
    }{\sqrt{d}}
    \right)\mathbf{V},
    \label{eq:3d_rope}
\end{equation}
where $\mathcal{R}$ denotes 3D RoPE, $d$ is the attention head dimension, 
and $\mathbf{X}_q$ and $\mathbf{X}_k$ are voxel centers in the contracted space, i.e., $\mathbf{X}_q=\mathbf{X}_k=\{\mathbf{c}_i\}_{i=1}^{K}$.

\noindent\textbf{Voxel-to-Context Cross-Attention.}
To incorporate complementary geometric cues from the frontend, we perform cross-attention between voxel tokens and frontend context tokens.
However, voxel tokens are spatially organized in 3D, whereas context tokens are associated with 2D image patches, making their geometric relationships difficult to capture directly.
To bridge this gap, we introduce \emph{Context-Lifted Positional Embedding} (CLiPE), a parameter-free technique that lifts context tokens into a shared 3D coordinate space for spatially grounded cross-attention.
For each context token $j$ corresponding to an image patch $\Omega_j$ in view $m$, we compute its 3D position as
\begin{equation}
    \mathbf{p}^{\mathrm{ctx}}_j =
    f\left(
    \frac{
        \operatorname{median}_{\mathbf{u}\in\Omega_j}
        P_m(\mathbf{u})-\boldsymbol{\mu}
    }{s}
    \right),
    \label{eq:context_lifting}
\end{equation}
where the median is computed independently along each coordinate dimension, and $f$ denotes the scene contraction in Eq.~\eqref{eq:scene_contraction}.
The patch-wise median provides a robust estimate of each context token's 3D position, reducing sensitivity to noisy geometric predictions.
We then apply 3D RoPE following Eq.~\eqref{eq:3d_rope}, using voxel centers $\{\mathbf{c}_i\}$ as query positions and lifted context positions $\{\mathbf{p}^{\mathrm{ctx}}_j\}$ as key positions.
By establishing a shared spatial reference between voxel and context tokens, CLiPE enables cross-attention to explicitly encode relative 3D geometric relationships when integrating frontend context into structured voxel features.

\subsection{Surface Decoder}
\label{sec:decoder}

The surface decoder progressively reconstructs high-resolution, surface-aligned oriented points from the Structured Scene States using a self-pruning upsampler followed by a lightweight oriented point prediction head.

\noindent\textbf{Self-pruning Upsampler.}
Following XCube~\cite{ren2024xcube}, the upsampler progressively increases the spatial resolution from $R_{\mathrm{neck}}$ to $R_{\mathrm{out}}$. At each stage, sparse convolutions refine the features and predict which subdivided voxels should be activated, preventing cubic growth in memory consumption. Progressive subdivision also enables the decoder to recover missing local structures and correct geometric inaccuracies within supported regions of frontend predictions.

\noindent\textbf{Oriented Point Head.}
For each active output voxel, the prediction head produces an oriented, colored point consisting of a local position offset, a unit surface normal, and an RGB color. 
Position offsets are predicted relative to voxel centers in the contracted coordinate space. The resulting point coordinates are then mapped back to the original Euclidean space through inverse contraction, while surface normals and RGB colors are predicted directly in their respective output spaces.

\subsection{Training}
\label{sec:training}

\noindent\textbf{Geometry Alignment and Occupancy Supervision.}
We construct geometric supervision directly from RGB-D observations without requiring high-quality ground-truth meshes. Specifically, ground-truth points unprojected from depth maps are first aligned with the frontend predictions using robust similarity estimation following~\cite{deng2026vggtlong}. We then apply the same scene normalization and contraction mapping to both point sets. The aligned ground-truth points are voxelized, with voxels containing at least one ground-truth surface point labeled as occupied.

\noindent\textbf{Training Objectives.}
We train VSurf end-to-end while keeping the geometry transformer frontend frozen, using occupancy and oriented point reconstruction losses:
\begin{equation}
\mathcal{L}
=
\lambda_1\mathcal{L}_{\mathrm{occ}}
+
\lambda_2\mathcal{L}_{\mathrm{point}}.
\label{eq:training_loss}
\end{equation}
The occupancy loss $\mathcal{L}_{\mathrm{occ}}$ supervises both the bottleneck occupancy predictor and the self-pruning upsampler using binary cross-entropy against ground-truth surface occupancy. Following~\cite{ren2024xcube,xiang2026trellis2}, we adopt teacher-guided training, where ground-truth occupancy determines active-voxel selection during training, while the corresponding predictors learn to estimate these masks for inference.
The point reconstruction loss $\mathcal{L}_{\mathrm{point}}$ supervises the predicted oriented points using voxelized ground-truth RGB-D observations. We apply $\ell_1$ losses to point offsets and RGB colors, together with a cosine similarity loss for surface normals.

\noindent\textbf{Implementation Details.}
We set the input, bottleneck, and output voxel resolutions to $R_{\mathrm{in}}=1024$, $R_{\mathrm{neck}}=64$, and $R_{\mathrm{out}}=1024$, respectively. The voxel transformer consists of 8 interleaved pairs of global voxel self-attention and geometric cross-attention, followed by 8 additional self-attention blocks. We train the model for 50K iterations on 8 NVIDIA H800 GPUs, taking approximately 2 days. We use a learning rate of $3\times10^{-4}$ with cosine decay and 5K warm-up iterations, BF16 mixed precision, and gradient clipping with a maximum norm of 1.0.
Training datasets are detailed in the supplementary material.

%% file: sec/4_experiment.tex
\begin{figure*}[!t]
    \centering
    \includegraphics[width=0.99\textwidth]{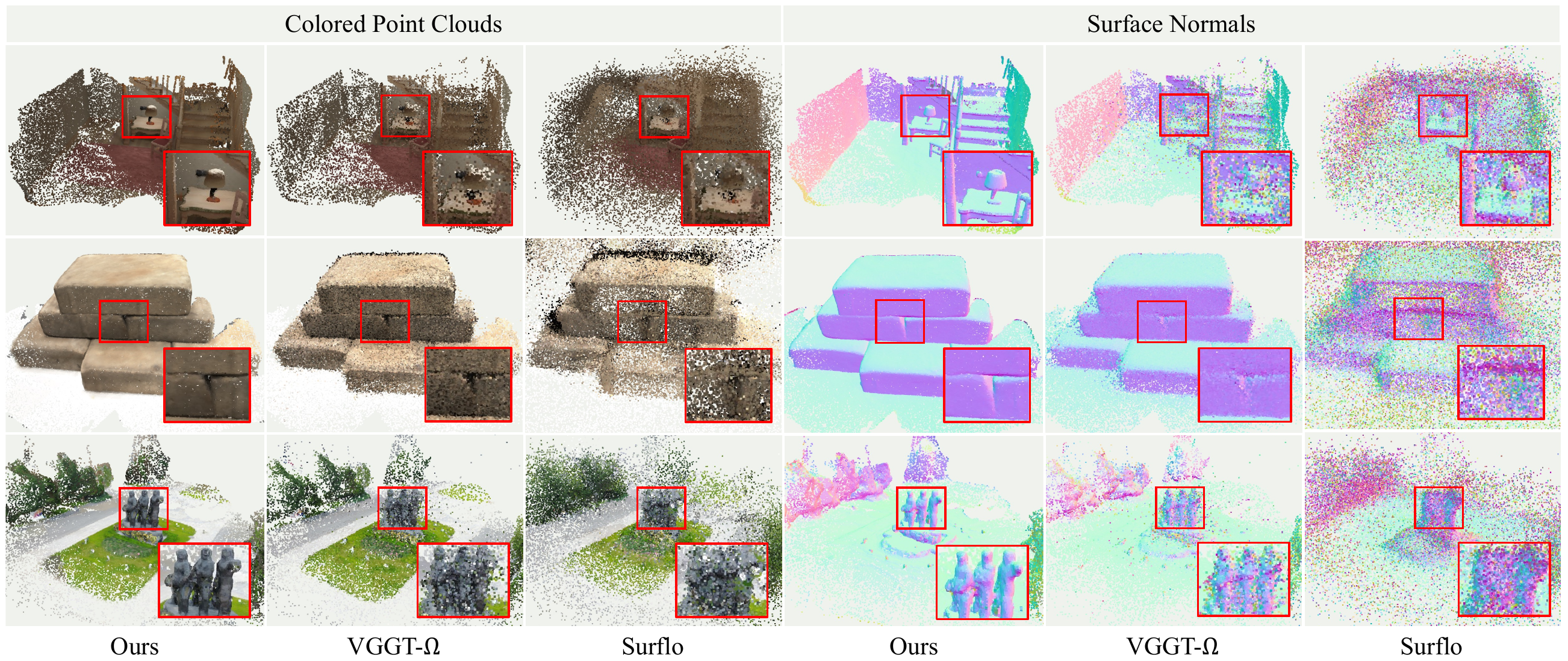}
    \caption{
        Qualitative comparison of surface reconstruction with VGGT-$\Omega$~\cite{wang2026vggtomega} and Surflo~\cite{guedon2026surflo}.
        We visualize colored point clouds (left) and surface normals (right) from the same viewpoints.
        Compared with the baselines, VSurf produces more coherent surface geometry with fewer scattered points and better-preserved local structures. Red boxes highlight fine-grained geometric details.
    }
    \label{fig:feed-forward-surface}
\end{figure*}

\section{Experiments}
\label{sec:experiments}

We evaluate VSurf on feed-forward surface reconstruction.
We also study the contributions of individual components, positional embeddings in context fusion, the number of input views, and the choice of frontend.
All inference experiments are conducted on a single NVIDIA H800 GPU.

\subsection{Feed-forward Surface Reconstruction}
\label{sec:reconstruction_comparisons}

\noindent\textbf{Datasets.}
We evaluate the surface reconstruction quality of VSurf on five datasets: 7-Scenes~\cite{shotton2013sevenscenes}, N-RGBD~\cite{azinovic2022nrgbd}, ScanNet++~\cite{yeshwanth2023scannetpp}, BMVS~\cite{yao2020blendedmvs}, and DTU~\cite{jensen2014DTU}.
This selection covers a wide range of indoor, outdoor, and object-level scenes, all with high-quality reference geometry. 
We uniformly sample 100 input images for each scene with more than 100 images and use all available images for the remaining scenes.
For ScanNet++ and BMVS, which are also used for training, we randomly select 20 held-out scenes from each dataset, ensuring no overlap with the training set. 

\noindent\textbf{Baselines.}
We compare VSurf with five representative per-view methods: VGGT~\cite{wang2025vggt}, MapAnything~\cite{keetha2026mapanything}, $\pi^3$~\cite{wang2026pi3}, Depth Anything 3 (DA3)~\cite{depthanything3}, and VGGT-$\Omega$~\cite{wang2026vggtomega}, and two global-state methods: NOVA3R~\cite{chen2026nova3r} and Surflo~\cite{guedon2026surflo}.
We use the Giant variant of DA3 and evaluate Surflo in its plain mode without test-time optimization.
Following Surflo~\cite{guedon2026surflo}, for per-view methods, we fuse the predicted depth maps using TSDF fusion~\cite{curless1996tsdf} and uniformly sample 100K points from the resulting meshes.
For global-state methods and VSurf, we first downsample the predicted surface points using the same voxel size as TSDF fusion, then sample 100K points for evaluation.
We uniformly sample 1M points from the scene reference geometry as ground truth.

\noindent\textbf{Metrics.}
During evaluation, we align the predicted camera poses using Umeyama alignment~\cite{umeyama1991least}.
To separate errors in global registration from surface reconstruction, we apply Iterative Closest Point (ICP) registration~\cite{rusinkiewicz2001icp} to register the predicted geometry to the ground-truth coordinate system. 
For consistent evaluation, we report Chamfer distance (CD) as a percentage of the ground-truth scene diagonal, F1 at a threshold of 0.5\% of this diagonal, and bidirectional normal consistency (NC) using cosine similarity. F1 and NC are reported in percent.
We also report the average inference time across all 5 datasets in seconds, excluding data loading and postprocessing. Frontend time is included for Surflo, NOVA3R and our method.

\input{tables/1_feed_forward_surface}
\noindent\textbf{Results.}
Table~\ref{tab:feed_forward_surface} shows that VSurf achieves the best CD, F1, and NC across all five datasets, improving surface accuracy and normal consistency across indoor, outdoor, and object-level scenes. VSurf runs in 2.6 seconds per scene on average, adding 0.8 seconds to its VGGT-$\Omega$ frontend and remaining faster than both global-state baselines.
Figure~\ref{fig:feed-forward-surface} provides complementary qualitative comparisons. VSurf recovers more coherent surfaces and cleaner normal fields than VGGT-$\Omega$ and Surflo. The highlighted regions show better-preserved local structures and fewer scattered points.

\input{tables/2_component_ablation}
\subsection{Ablation Studies}
\label{sec:ablations}

\begin{figure}[ht]
    \centering
    \includegraphics[width=0.99\columnwidth]{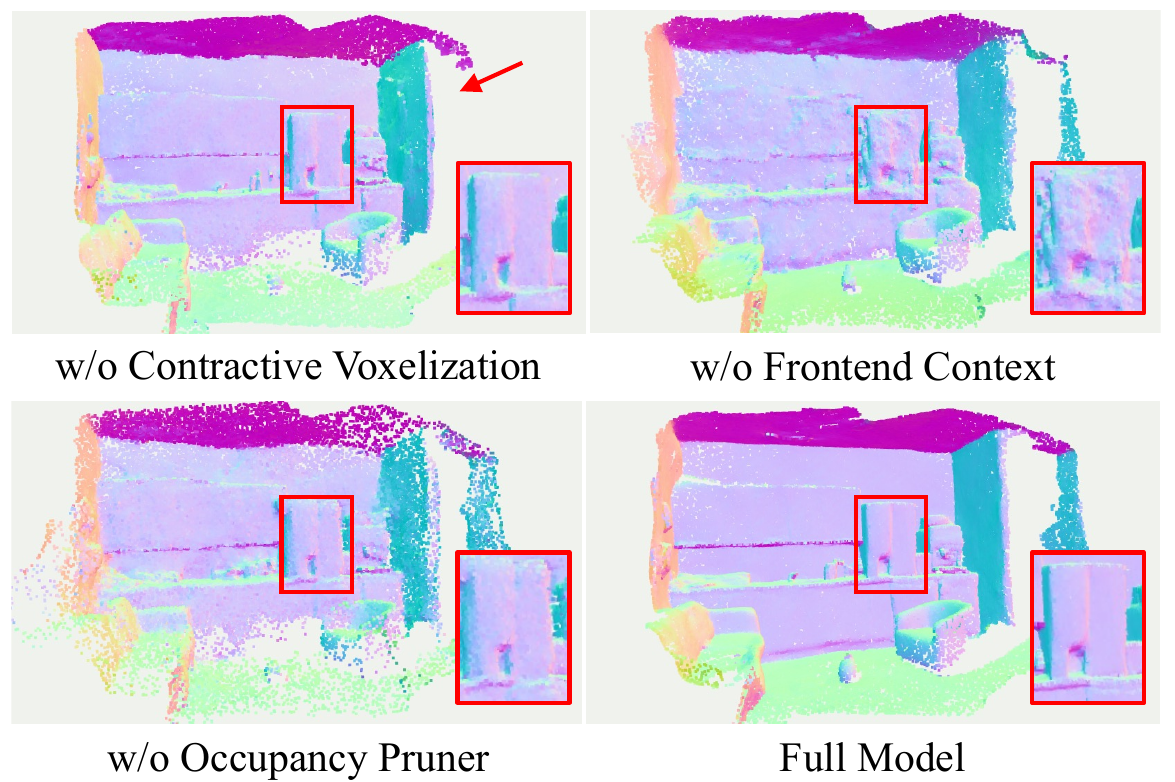}
    \caption{
        \textbf{Qualitative comparison of model components.} Surface normals reveal missing distant structure without contractive voxelization (arrow), rough surfaces without frontend context (inset), and residual floaters without the occupancy pruner. 
    }
    \label{fig:ablation}
\end{figure}

To validate our design, we remove one component at a time from the full model, yielding three ablated variants.
All variants are trained from scratch with the same protocol as the full model.
Quantitative results on N-RGBD~\cite{azinovic2022nrgbd} are reported in Table~\ref{tab:component_ablation}, with visual comparisons in Fig.~\ref{fig:ablation}.

\noindent \textbf{w/o Contractive Voxelization.}
We replace contractive voxelization with a robust uniform voxelization strategy: 
we first derive a bounding box using the 1st--99th percentile range of predicted points, then expand the bounding box by a factor of 1.1 and discretize the points within the expanded bounding box uniformly at the same resolution as in the full model.
Removing contraction worsens CD and F1 and increases runtime, with missing distant structure visible in Fig.~\ref{fig:ablation}.
We attribute this to two factors: (1) percentile cropping can remove valid structure even after expanding the bounding box, and (2) frontend errors are larger in distant regions, so predicted and ground-truth voxel supports are poorly aligned there, which weakens supervision.
Contractive voxelization, in contrast, compresses distant points and improves this alignment.

\noindent \textbf{w/o Frontend Context.}
To examine the complementary effect of frontend context, we replace all cross-attention blocks with self-attention among voxel tokens, so the multiscale context tokens are no longer used.
This variant performs worst on all three quality metrics.
Figure~\ref{fig:ablation} shows rougher surfaces and weaker local detail without frontend context, indicating that it provides complementary geometric information to the pointmaps.

\noindent \textbf{w/o Occupancy Pruner.}
We remove the occupancy pruner between the transformer and the progressive surface decoder.
Without it, CD and NC worsen and runtime increases slightly. Noisy voxels from the frontend are carried into the decoder, producing visible floaters in Fig.~\ref{fig:ablation}. These results support pruning unsupported voxels before passing them to the progressive surface decoder.

\subsection{Analysis}
\label{sec:analysis}

\noindent\textbf{Positional embedding.}
Table~\ref{tab:positional_embedding_ablation} compares three positional embedding strategies on N-RGBD~\cite{azinovic2022nrgbd}: 
(1) no positional embeddings (No PE), 
(2) coordinate injection (Coord. Injection) which adapts the 3D positional encoding in Surflo~\cite{guedon2026surflo} by adding Fourier-encoded 3D positions to voxel and context tokens.
and (3) our CLiPE.
Coordinate injection slightly improves F1 and NC over No PE, whereas CLiPE achieves the best values for all three metrics.

\input{tables/4_positional_embedding_ablation}

\begin{figure}[t]
    \centering
    \includegraphics[width=0.95\columnwidth]{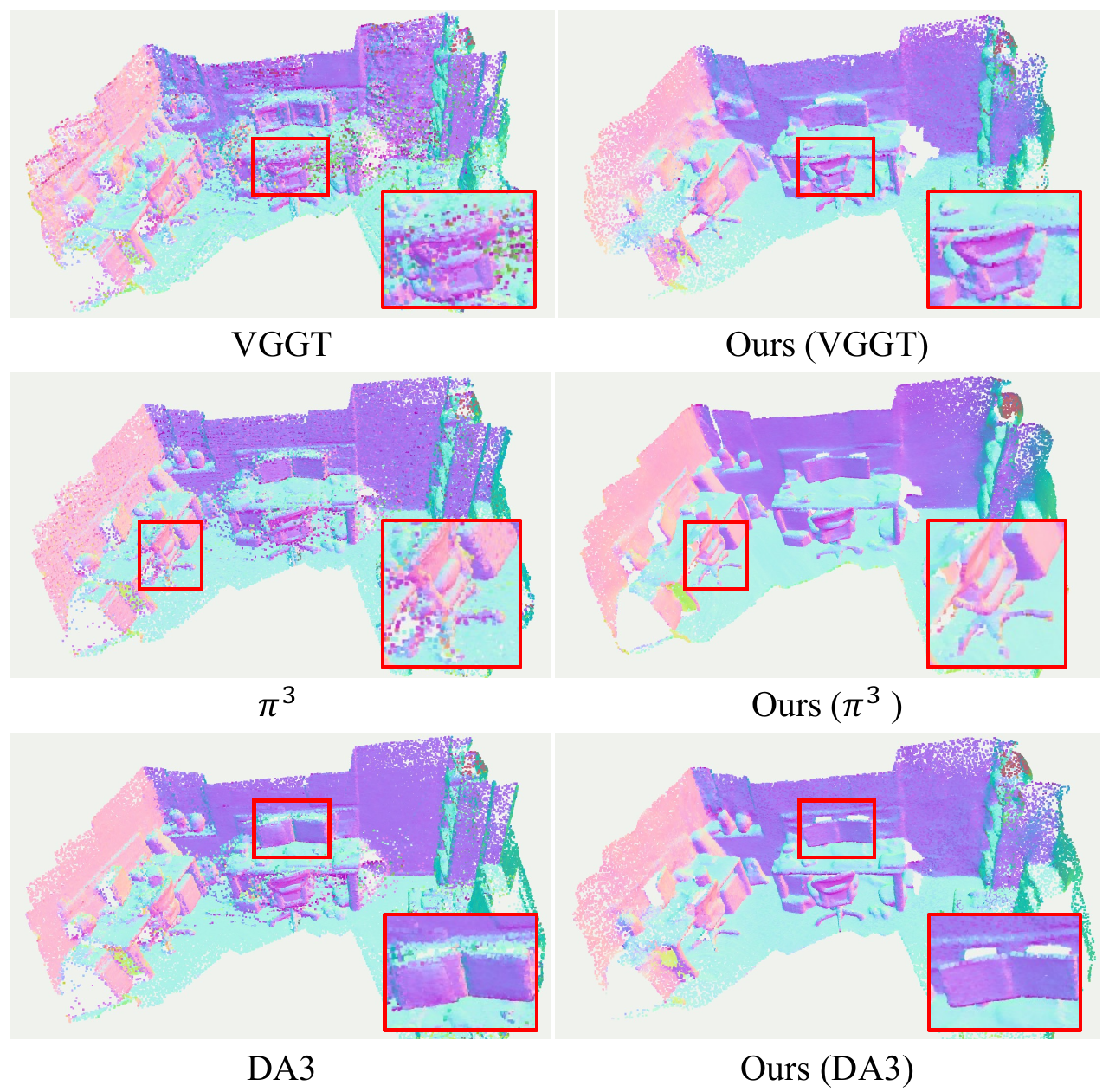}
    \caption{
        \textbf{Surface reconstruction with different frontends.} Surface normals compare each frontend with its corresponding VSurf variant. Across VGGT, $\pi^3$, and DA3, VSurf reduces scattered points and produces more coherent surfaces. 
    }
    \label{fig:frontend}
\end{figure}

\noindent\textbf{Different frontends.}
We evaluate VSurf with three widely used geometry transformers: VGGT, $\pi^3$, and DA3, to assess its compatibility with different frontends. Table~\ref{tab:frontends} shows consistent improvements in CD, F1, and NC across all three frontends on 7-Scenes~\cite{shotton2013sevenscenes}. 
These gains require 0.9--1.1 seconds of additional runtime. Figure~\ref{fig:frontend} shows fewer scattered points and more coherent surface normals, supporting the applicability of our framework for various frontends.

\input{tables/3_frontends}

\noindent\textbf{Different number of input views.}
We evaluate VSurf on 7-Scenes~\cite{shotton2013sevenscenes} using 4, 32, 128, and 256 input images per scene to assess how the number of views affects reconstruction quality and computational cost. 
As shown in Table~\ref{tab:input_view_count}, reconstruction quality improves across all three metrics as the number of views increases. However, increasing from 128 to 256 views yields only small quality gains while roughly tripling runtime, indicating diminishing returns from additional views.

\input{tables/5_input_view_count}

\begin{figure}[ht]
    \centering
    \includegraphics[width=0.99\columnwidth]{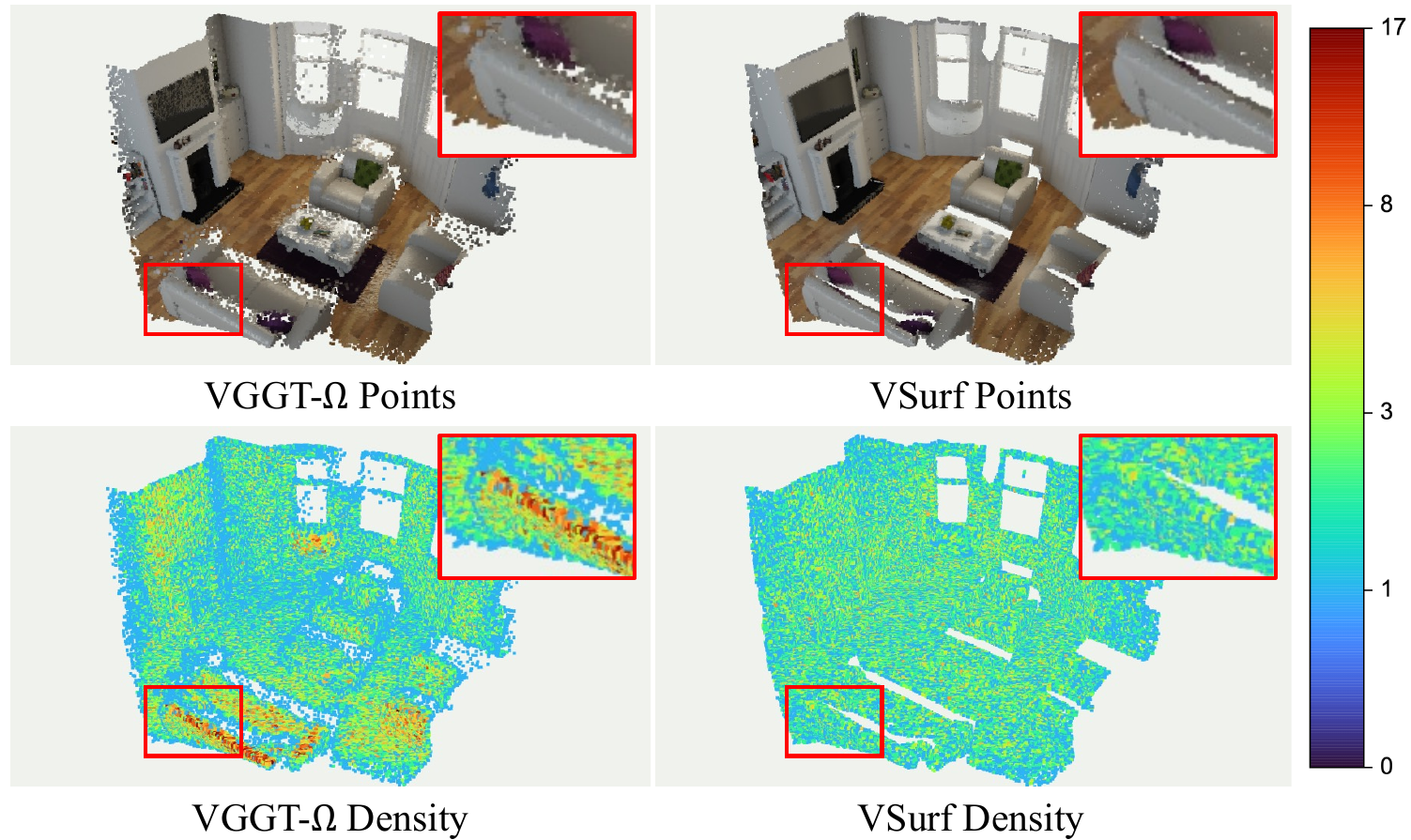}
    \caption{\textbf{Spatial point distribution.} Colored point clouds (top) and local point densities on a logarithmic scale (bottom) compare VGGT-$\Omega$ with VSurf. VSurf reduces localized density concentrations while preserving scene structure.}
    \label{fig:density}
\end{figure}

\noindent\textbf{Spatial point distribution.}
In Fig.~\ref{fig:density}, we visualize RGB-colored point clouds (top) and their local point densities on a logarithmic scale (bottom) for VGGT-$\Omega$~\cite{wang2026vggtomega} and VSurf. 
The per-view pointmaps produced by VGGT-$\Omega$ exhibit irregular spatial sampling and localized high-density concentrations. In contrast, VSurf produces a more balanced point distribution through reconstruction from Structured Scene States, reducing local point redundancy while preserving coherent scene geometry.

\begin{figure}[t]
    \centering
    \includegraphics[width=0.90\columnwidth,pagebox=cropbox]{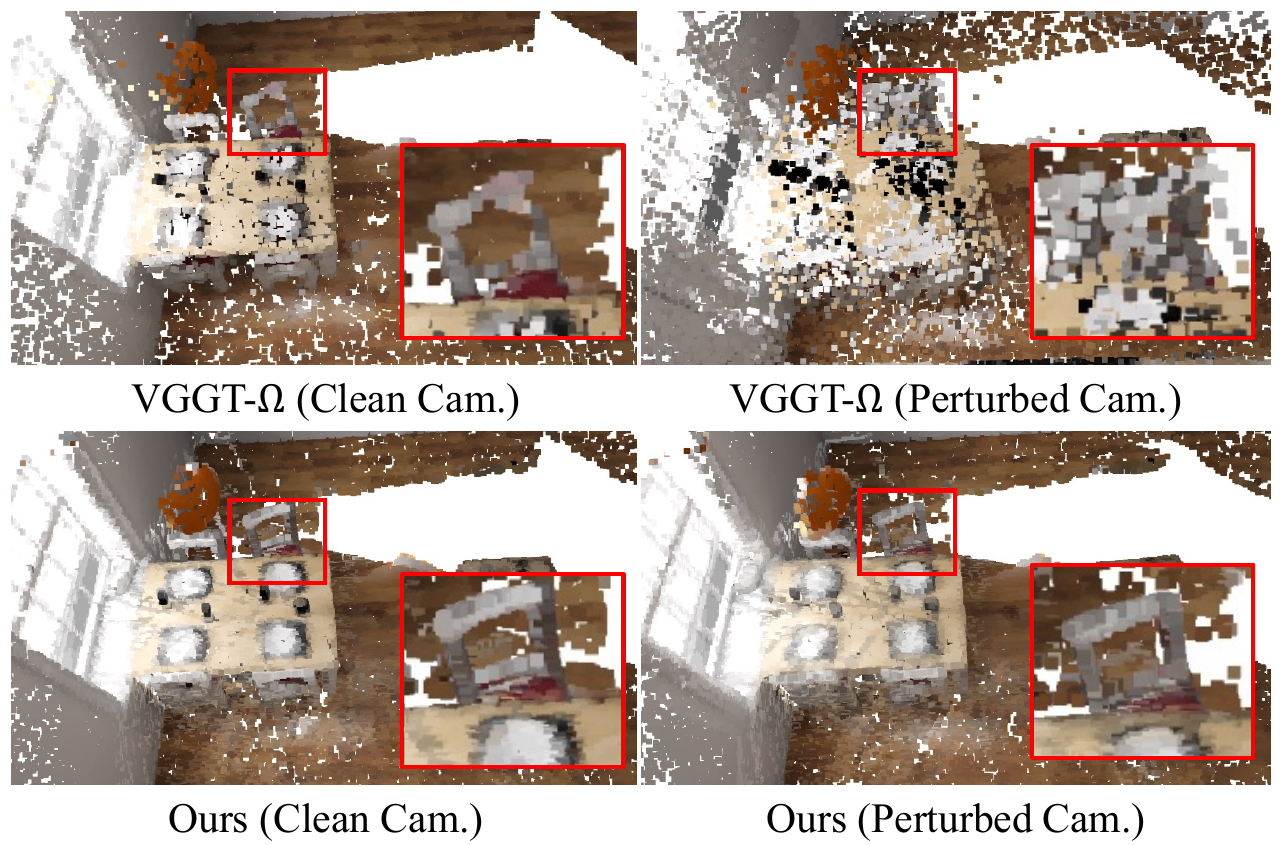}
    \caption{\textbf{Robustness to camera pose perturbations.} VSurf preserves more coherent local geometry under camera perturbations.}
    \label{fig:robustness}
\end{figure}

\noindent\textbf{Robustness.}
To assess sensitivity to imperfect inputs, we compare VSurf with VGGT-$\Omega$~\cite{wang2026vggtomega} on N-RGBD~\cite{azinovic2022nrgbd} under clean and perturbed camera inputs. 
We generate independent Gaussian pose errors per camera, with an RMS rotation of $1^\circ$ and an RMS translation of 1\% of the clean VGGT-$\Omega$ point-cloud radius.
Table~\ref{tab:camera_robustness} shows that VSurf outperforms VGGT-$\Omega$ across all three metrics under both clean and perturbed inputs, with smaller degradation under perturbations. This indicates greater robustness to the tested camera pose errors.
Fig.~\ref{fig:robustness} provides a qualitative comparison: VSurf preserves clearer local structures under camera perturbations, while VGGT-$\Omega$ exhibits more scattered geometry in the highlighted regions.

\input{tables/7_camera_robustness}

\noindent \textbf{Limitations. }
VSurf assumes static scenes and may fail to recover correct scene structure when the pretrained frontend produces severely inaccurate geometry. Its fixed voxel decoding resolution also limits the preservation of fine details in very large scenes. We refer readers to the supplementary material for detailed analysis and failure cases.

%% file: tables/1_feed_forward_surface.tex
\begin{table*}[t]
    \centering
    \caption{Feed-forward surface reconstruction on 7-Scenes~\cite{shotton2013sevenscenes}, N-RGBD~\cite{azinovic2022nrgbd}, ScanNet++~\cite{yeshwanth2023scannetpp}, BMVS~\cite{yao2020blendedmvs}, and DTU~\cite{jensen2014DTU}.
    CD is expressed as a percentage of the ground-truth diagonal.
    F1 uses a 0.5\% threshold. Both F1 and NC are reported in percent.
    Best results are in bold; second-best results are underlined.}
    \label{tab:feed_forward_surface}
    \footnotesize
    \setlength{\tabcolsep}{2.2pt}
    \begin{tabular*}{\textwidth}{@{\extracolsep{\fill}}l*{16}{c}@{}}
        \toprule
        Method
        & \multicolumn{3}{c}{7-Scenes}
        & \multicolumn{3}{c}{N-RGBD}
        & \multicolumn{3}{c}{ScanNet++}
        & \multicolumn{3}{c}{BMVS}
        & \multicolumn{3}{c}{DTU}
        & \multirow{2}{*}{Time (s)$\downarrow$} \\
        \cmidrule(lr){2-4}
        \cmidrule(lr){5-7}
        \cmidrule(lr){8-10}
        \cmidrule(lr){11-13}
        \cmidrule(lr){14-16}
        & CD$\downarrow$ & F1$\uparrow$ & NC$\uparrow$
        & CD$\downarrow$ & F1$\uparrow$ & NC$\uparrow$
        & CD$\downarrow$ & F1$\uparrow$ & NC$\uparrow$
        & CD$\downarrow$ & F1$\uparrow$ & NC$\uparrow$
        & CD$\downarrow$ & F1$\uparrow$ & NC$\uparrow$
        & \\
        \midrule
        \multicolumn{17}{@{}l}{\textit{Per-view}} \\
        VGGT~\cite{wang2025vggt}
        & 1.59 & 57.07 & 73.81
        & \underline{0.43} & 80.70 & 88.15
        & 0.81 & 71.76 & 82.68
        & 0.61 & 73.23 & 77.91
        & 0.44 & 80.60 & 88.53
        & 3.4 \\
        MapAnything~\cite{keetha2026mapanything}
        & 1.65 & 55.45 & 73.73
        & 1.30 & 55.28 & 80.08
        & 1.38 & 41.49 & 76.49
        & \underline{0.54} & 71.08 & 77.31
        & 2.10 & 40.66 & 79.90
        & \underline{2.2} \\
        $\pi^3$~\cite{wang2026pi3}
        & \underline{1.14} & \underline{57.92} & 73.16
        & \underline{0.43} & 79.22 & 88.19
        & \underline{0.81} & \underline{72.22} & 82.46
        & \underline{0.54} & \underline{76.29} & 73.68
        & 0.40 & 81.27 & \underline{88.60}
        & 2.5 \\
        DA3~\cite{depthanything3}
        & 1.81 & 57.20 & \underline{75.04}
        & 0.46 & 81.77 & 88.54
        & 0.83 & 67.96 & \underline{82.72}
        & 0.57 & 75.21 & 78.43
        & 0.40 & 81.04 & 88.43
        & 3.1 \\
        VGGT-$\Omega$~\cite{wang2026vggtomega}
        & 1.43 & 55.52 & 73.65
        & 0.44 & \underline{83.28} & \underline{88.65}
        & 1.12 & 71.95 & 81.10
        & 0.58 & 75.15 & \underline{78.50}
        & \underline{0.39} & \underline{81.98} & 88.47
        & \textbf{1.8} \\
        \midrule
        \multicolumn{17}{@{}l}{\textit{Global-state}} \\
        NOVA3R~\cite{chen2026nova3r}
        & 2.52 & 29.76 & 54.87
        & 1.79 & 35.49 & 42.66
        & 2.60 & 27.18 & 55.56
        & 1.80 & 42.89 & 59.18
        & 2.32 & 59.37 & 73.35
        & 12.0 \\
        Surflo~\cite{guedon2026surflo}
        & 1.53 & 43.14 & 58.64
        & 1.23 & 48.17 & 66.51
        & 1.34 & 33.44 & 61.14
        & 1.14 & 55.54 & 62.73
        & 0.58 & 80.20 & 76.16
        & 10.4 \\
        \midrule
        \textbf{Ours}
        & \textbf{0.98} & \textbf{59.89} & \textbf{76.44}
        & \textbf{0.35} & \textbf{86.52} & \textbf{89.98}
        & \textbf{0.72} & \textbf{77.84} & \textbf{84.59}
        & \textbf{0.43} & \textbf{77.91} & \textbf{80.17}
        & \textbf{0.34} & \textbf{83.32} & \textbf{89.41}
        & 2.6 \\
        \bottomrule
    \end{tabular*}
\end{table*}

%% file: tables/2_component_ablation.tex
\begin{table}[ht]
    \centering
    \caption{Model component ablations on N-RGBD~\cite{azinovic2022nrgbd}. Each variant removes one component from the full model.}
    \label{tab:component_ablation}
    \footnotesize
    \setlength{\tabcolsep}{2.5pt}
    \begin{tabular*}{\columnwidth}{@{\extracolsep{\fill}}lcccc@{}}
        \toprule
         & CD$\downarrow$ & F1$\uparrow$ & NC$\uparrow$ & Time (s)$\downarrow$ \\
        \midrule
        w/o Contractive Voxelization & 0.41 & 84.67 & 88.85 & 4.2 \\
        w/o Frontend Context & 0.42 & 83.92 & 87.70 & \textbf{3.1} \\
        w/o Occupancy Pruner & 0.39 & 85.55 & 88.58 & 3.5 \\
        \midrule
        Full model & \textbf{0.35} & \textbf{86.52} & \textbf{89.98} & 3.4 \\
        \bottomrule
    \end{tabular*}
\end{table}

%% file: tables/4_positional_embedding_ablation.tex
\begin{table}[t]
    \centering
    \caption{Ablation of positional embedding (PE) in context fusion on N-RGBD~\cite{azinovic2022nrgbd}.}
    \label{tab:positional_embedding_ablation}
    \footnotesize
    \setlength{\tabcolsep}{2.5pt}
    \begin{tabular*}{0.95\columnwidth}{@{\extracolsep{\fill}}lccc@{}}
        \toprule
         & CD$\downarrow$ & F1$\uparrow$ & NC$\uparrow$ \\
        \midrule
        No PE & 0.38 & 84.44 & 87.48 \\
        Coord. Injection & 0.38 & 84.58 & 87.51 \\
        \midrule
        \textbf{CLiPE (Ours)} & \textbf{0.35} & \textbf{86.52} & \textbf{89.98} \\
        \bottomrule
    \end{tabular*}
\end{table}

%% file: tables/3_frontends.tex
\begin{table}[t]
    \centering
    \caption{Performance with different frontends on 7-Scenes~\cite{shotton2013sevenscenes}.
    Parentheses indicate the frontend used by our method.}
    \label{tab:frontends}
    \footnotesize
    \setlength{\tabcolsep}{2.5pt}
    \begin{tabular*}{0.95\columnwidth}{@{\extracolsep{\fill}}lcccc@{}}
        \toprule
         & CD$\downarrow$ & F1$\uparrow$ & NC$\uparrow$ & Time (s)$\downarrow$ \\
        \midrule
        VGGT & 1.59 & 57.07 & 73.81 & 4.2 \\
        Ours (VGGT) & \textbf{1.23} & \textbf{58.45} & \textbf{76.41} & 5.1 \\
        \midrule
        $\pi^3$ & 1.14 & 57.92 & 73.16 & 3.3 \\
        Ours ($\pi^3$) & \textbf{0.99} & \textbf{59.49} & \textbf{75.89} & 4.2\\
        \midrule
        DA3 & 1.81 & 57.20 & 75.04 & 3.9 \\
        Ours (DA3) & \textbf{1.02} & \textbf{59.13} & \textbf{76.26} & 5.0 \\
        \bottomrule
    \end{tabular*}
\end{table}

%% file: tables/5_input_view_count.tex
\begin{table}[t]
    \centering
    \caption{Effect of the number of input views on VSurf reconstruction quality and runtime on 7-Scenes~\cite{shotton2013sevenscenes}.}
    \label{tab:input_view_count}
    \footnotesize
    \setlength{\tabcolsep}{2.5pt}
    \begin{tabular*}{0.95\columnwidth}{@{\extracolsep{\fill}}lcccc@{}}
        \toprule
        Input views & CD$\downarrow$ & F1$\uparrow$ & NC$\uparrow$ & Time (s)$\downarrow$ \\
        \midrule
        4   & 1.26 & 57.63 & 74.42 & \textbf{0.38} \\
        32  & 1.03 & 58.82 & 76.33 & 1.47 \\
        128 & 0.97 & 59.98 & 76.64 & 5.24 \\
        256 & \textbf{0.95} & \textbf{60.07} & \textbf{76.73} & 15.8 \\
        \bottomrule
    \end{tabular*}
\end{table}

%% file: tables/7_camera_robustness.tex
\begin{table}[t]
    \centering
    \caption{Robustness to camera input perturbations on N-RGBD~\cite{azinovic2022nrgbd}. We compare VGGT-$\Omega$ and VSurf under clean and perturbed camera inputs. }
    \label{tab:camera_robustness}
    \footnotesize
    \setlength{\tabcolsep}{2.5pt}
    \begin{tabular*}{\columnwidth}{@{\extracolsep{\fill}}llccc@{}}
        \toprule
        Method & Camera & CD$\downarrow$ & F1$\uparrow$ & NC$\uparrow$ \\
        \midrule
        \multirow{2}{*}{VGGT-$\Omega$} & Clean & 0.44 & 83.28 & 88.65 \\
        & Perturbed & 0.54 & 75.07 & 83.46 \\
        \midrule
        \multirow{2}{*}{VSurf} & Clean & \textbf{0.35} & \textbf{86.52} & \textbf{89.98} \\
        & Perturbed & \textbf{0.39} & \textbf{82.94} & \textbf{88.22} \\
        \bottomrule
    \end{tabular*}
\end{table}

%% file: sec/5_conclusion.tex
\section{Conclusion}
\label{sec:conclusion}

We presented VSurf, a feed-forward framework for reconstructing coherent 3D surfaces from unposed multi-view images. VSurf consolidates noisy per-view geometry into Structured Scene States through contractive voxelization, spatially grounded context fusion, and occupancy pruning. A progressive sparse decoder transforms these states into detailed, surface-aligned oriented points. Experiments across five datasets demonstrate improved geometric accuracy and normal consistency over existing feed-forward methods, while ablations confirm the contributions of the core components. Consistent gains across multiple geometry frontends further support the effectiveness of this structured scene representation. Future work will explore dynamic scenes, greater robustness to inaccurate frontend predictions, and scalable decoding for larger environments.


%% file: sec/X_suppl.tex
\clearpage
\maketitlesupplementary
\appendix

\section*{Overview}
This supplementary material provides details of 3D rotary positional embeddings, training datasets, and the implementation of VSurf.
We present additional evaluations of global self-attention, runtime and memory usage, test-time resolution scaling, and mesh reconstruction, followed by a discussion of limitations and future directions.

\section{Details of 3D RoPE}
\label{sec:suppl_3d_rope}
Extending rotary positional embeddings (RoPE) to 3D has been investigated in previous works, including VolT~\cite{yilmaz2026volt} and LitePT~\cite{yue2026litept}.
We include the details here for the sake of completeness.
The key idea is to partition the query and key channels into three groups and apply rotary embeddings independently along the three spatial axes.

For a single attention head, let $\mathbf{q},\mathbf{k}\in\mathbb{R}^{d}$ denote query and key vectors.
We write $\mathbf{q}=\operatorname{concat}(\mathbf{q}_x,\mathbf{q}_y,\mathbf{q}_z)$, and similarly for $\mathbf{k}$, where each axis group has an even dimension $d_a$ and $d_x+d_y+d_z=d$.
For axis $a\in\{x,y,z\}$, the rotary transformation at coordinate $t$ is
\begin{equation}
    R_a(t)=\operatorname{diag}\!\left(
    B(t\theta_{a,0}),\ldots,B(t\theta_{a,d_a/2-1})
    \right),
\end{equation}
where $\{\theta_{a,m}\}$ are fixed rotary frequencies and each $2\times2$ block rotates a pair of channels:
\begin{equation}
    B(\phi)=
    \begin{bmatrix}
        \cos\phi & -\sin\phi\\
        \sin\phi & \cos\phi
    \end{bmatrix}.
\end{equation}
For a token at position $\mathbf{p}=(p_x,p_y,p_z)$, the 3D rotary embedding is therefore
\begin{equation}
    \mathcal{R}(\mathbf{q},\mathbf{p})=
    \operatorname{concat}\!\left(
    R_x(p_x)\mathbf{q}_x,
    R_y(p_y)\mathbf{q}_y,
    R_z(p_z)\mathbf{q}_z
    \right).
\end{equation}
The same transformation is applied to keys, while values remain unchanged.
Since $R_a(u)^\top R_a(v)=R_a(v-u)$, the dot product between a query at $\mathbf{p}_i$ and a key at $\mathbf{p}_j$ satisfies
\begin{equation}
\begin{aligned}
    &\mathcal{R}(\mathbf{q}_i,\mathbf{p}_i)^\top
    \mathcal{R}(\mathbf{k}_j,\mathbf{p}_j)\\
    &\qquad=\sum_{a\in\{x,y,z\}}
    \mathbf{q}_{i,a}^{\top}R_a(p_{j,a}-p_{i,a})\mathbf{k}_{j,a}.
\end{aligned}
\end{equation}
Thus, positional information enters attention through relative 3D offsets, without constructing an explicit pairwise positional embedding.

In VSurf, these rotations use positions in the shared contracted coordinate space.
For global voxel self-attention, both query and key positions are voxel centers $\mathbf{c}_i$.
For voxel-to-context cross-attention, query positions are voxel centers, while key positions are the lifted context coordinates $\mathbf{p}^{\mathrm{ctx}}_j$ from Eq.~\eqref{eq:context_lifting}.
The rotated queries and keys are then used in the scaled dot-product attention of Eq.~\eqref{eq:3d_rope}.

\section{Training Datasets}
\label{sec:suppl_training_data}
We train VSurf on 15 datasets, including ARKitScenes~\cite{baruch2021arkitscenes}, DL3DV~\cite{ling2024dl3dv}, Aria Synthetic Environments~\cite{pan2023aria}, Hypersim~\cite{roberts2021hypersim}, MegaSynth~\cite{jiang2025megasynth}, MVS-Synth~\cite{huang2018mvssynth}, OmniObject3D~\cite{wu2023omniobject3d}, ScanNet~\cite{dai2017scannet}, ScanNet++~\cite{yeshwanth2023scannetpp}, SceneNet~\cite{mccormac2017scenenet}, TartanAirV2~\cite{wang2020tartanair}, BlendedMVS~\cite{yao2020blendedmvs}, Virtual KITTI~\cite{cabon2020virtualkitti}, MidAir~\cite{fonder2019midair}, and WildRGB-D~\cite{xia2024wildrgbd}. These datasets cover real-world and synthetic environments, spanning object captures and diverse indoor and outdoor scenes.
We cap the number of frames per scene at 500 using uniform sampling.
Table~\ref{tab:suppl_training_datasets} summarizes the training datasets, including their sources, scene types, and numbers of scenes.

\input{tables/suppl_training_datasets}

\section{Additional Implementation Details}
We use a frozen VGGT-$\Omega$~\cite{wang2026vggtomega} frontend to estimate initial geometry and
extract image features. Input images have a long-edge resolution of
512 pixels, with aspect ratios sampled uniformly from $[0.33,1.0]$.
We follows the adaptive batching strategy from VGGT~\cite{wang2025vggt}.
During training, we uniformly sample $S\in\{1,\ldots,24\}$ views per
scene and dynamically set the per-GPU batch size to
$\lfloor 24/S\rfloor$ scenes.

We set the input, bottleneck, and output voxel resolutions to
$R_{\mathrm{in}}=1024$, $R_{\mathrm{neck}}=64$, and
$R_{\mathrm{out}}=1024$, respectively.
The sparse convolutional encoder operates at resolutions
$(1024,512,256,128,64)$ with channel dimensions
$(64,128,256,512,1024)$ and two residual sparse 3D convolution blocks from \cite{xiang2026trellis2} per stage.
Each block comprises a $3\times3\times3$ sparse convolution,
LayerNorm, and a two-layer MLP with SiLU activation and an expansion
ratio of 4.
Residual spatial-to-channel blocks downsample by a factor of 2.
The decoder reverses this resolution and channel schedule, using
two residual sparse 3D convolution blocks before each channel-to-spatial upsampling
block. Each upsampling block predicts occupancy for eight child
voxels, with ground-truth subdivision masks used during training.
Separate prediction heads output RGB colors, surface normals,
and local point offsets.

At the bottleneck, the voxel transformer contains eight alternating
pairs of geometric cross-attention and global voxel
self-attention, and then eight additional self-attention blocks.
All attention blocks use a feature dimension of 1024, 16 attention
heads, and an MLP expansion ratio of 4.
We add eight learnable register tokens to the voxel tokens. 
During training, we randomly retain at most 16,384 bottleneck voxel tokens per scene.
A two-block occupancy pruner operates at resolution $64^3$ after the transformer and before the surface decoder.

Ground-truth geometry is aligned to the frontend predictions using
a robust similarity transformation estimated from at most 16,384
point correspondences in a similar way to VGGT-Long~\cite{deng2026vggtlong}. We center each predicted scene using its
coordinate-wise median and normalize it by its median point radius
before applying scene contraction.
Ground-truth points undergo the corresponding normalization and
contraction to construct sparse supervision.
Ground-truth occupancy guides bottleneck pruning and decoder
subdivision during training.
We supervise pruning and subdivision using binary cross-entropy,
RGB colors and local point offsets using $\ell_1$ losses, and
surface normals using a cosine loss.
All five loss coefficients are set to 1, with subdivision losses
summed over decoder levels.

We train for 50,000 optimization steps on eight NVIDIA H800 GPUs
with 80\,GB memory each, taking approximately 37 hours.
We use AdamW with weight decay $0.01$ and a peak learning rate of
$3\times10^{-4}$, independent of the number of GPUs.
We apply linear warm-up over the first 5,000 steps, followed by
cosine decay to zero.
Training uses BF16 mixed precision, gradient checkpointing,
and gradient clipping with a maximum norm of 1.0,
without gradient accumulation.
The random seed is set to 42.

\section{Effectiveness of Global Self-Attention}
\label{sec:suppl_global_attention}

We evaluate the effectiveness of global self-attention on N-RGBD~\cite{azinovic2022nrgbd} by comparing VSurf with two architectural variants: 
(1) a fully convolutional architecture. 
This variant replaces the voxel transformer and shallow sparse backbone
with a sparse convolutional encoder--decoder similar to SC-VAE in~\cite{xiang2026trellis2}, while retaining
our RGB and geometry prediction heads.
The encoder uses channel dimensions $(128,256,512,1024)$ and block
counts $(4,8,16,4)$; the decoder reverses both schedules.
It uses a deterministic 1024-channel bottleneck and omits voxel
self-attention and image-feature cross-attention.
The encoder--decoder has approximately 831M parameters which is slightly larger than VSurf.
(2) a windowed-attention variant.
This variant replaces all 16 global voxel self-attention operations
with local attention over serialized voxel patches.
Successive self-attention blocks cycle through spatial serialization orders, whose sequence is randomly shuffled, following PointTransformerV3~\cite{wu2024ptv3}.
The eight geometric cross-attention blocks, feature dimensions,
MLPs, and positional encoding remain unchanged.

Table~\ref{tab:suppl_global_attention} shows that global attention achieves the best reconstruction quality across all three metrics and the lowest runtime among the compared architectures.
Compared with the fully convolutional variant, VSurf reduces CD from 0.51 to 0.35 and improves F1 and NC by 6.21 and 6.44 percentage points, respectively, while reducing runtime from 4.1 to 3.4 seconds and parameter count from 831M to 792M.
Compared with windowed attention at the same parameter count, global attention reduces CD from 0.40 to 0.35 and improves F1 and NC by 1.68 and 2.85 percentage points, respectively, while reducing runtime from 3.6 to 3.4 seconds.
The Point Transformer V3-style windowed-attention variant requires reordering and regrouping tokens under different spatial serialization orders, introducing additional overhead that makes it slower than global attention in our implementation.
These results support the effectiveness of scene-wide feature interactions for surface reconstruction, with global attention providing both higher reconstruction quality and lower runtime in this comparison.

\input{tables/suppl_global_attention}

\section{Runtime and Memory}
\label{sec:suppl_runtime_memory}

Table~\ref{6_input_frames} reports runtime and peak GPU memory on N-RGBD~\cite{azinovic2022nrgbd} for 4--300 input views, measuring VSurf separately from its VGGT-$\Omega$ frontend.
At 4--10 views, VSurf takes 0.10--0.16 seconds, slightly longer than the frontend's 0.06--0.13 seconds.
With more views, the frontend becomes the dominant runtime cost: at 300 views, VSurf takes 2.55 seconds compared with 16.28 seconds for VGGT-$\Omega$.
VSurf also uses less peak memory at every tested view count, reaching 20.83 GB versus 24.69 GB at 300 views.
Over the tested range, VSurf's runtime grows more slowly than that of the frontend as the number of views increases, while its peak GPU memory remains lower.

\input{tables/6_input_frames}

\section{Test-time Resolution Scaling}
\label{sec:suppl_resolution_scaling}

\begin{figure}[ht]
    \centering
    \includegraphics[width=0.95\columnwidth]{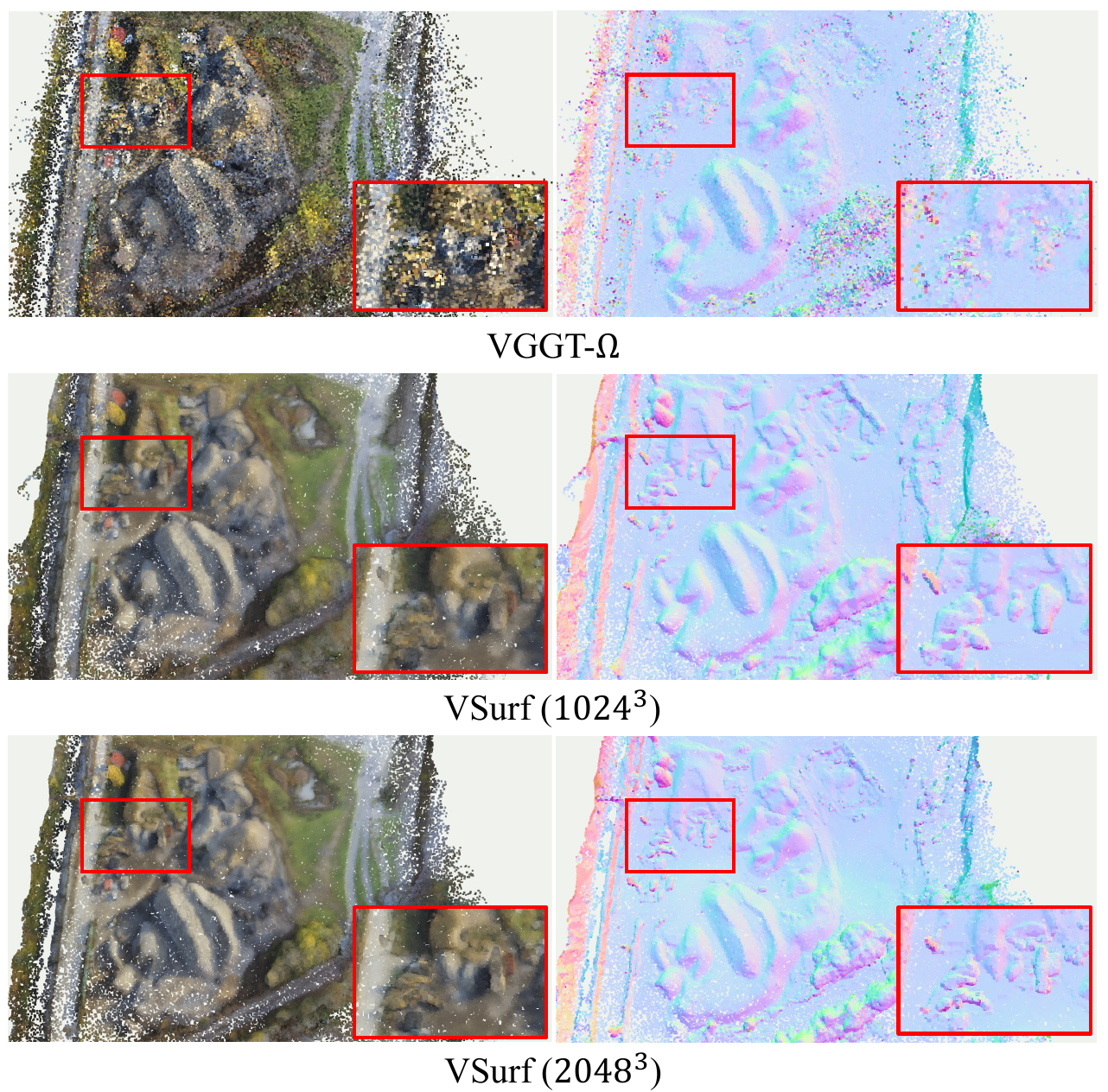}
    \caption{\textbf{Test-time resolution scaling on a large drone-captured scene.} RGB-colored (left) and normal-colored (right) reconstructions from VGGT-$\Omega$ and VSurf at output resolutions of $1024^3$ and $2048^3$. Red boxes and enlarged views highlight the finer details recovered at the higher resolution.}
    \label{fig:suppl_resolution_scaling}
\end{figure}

VSurf supports increasing the voxel resolution at test time to capture finer surface details and better accommodate larger scenes. 
For example, we can increase the input and output voxel resolutions from $1024^3$ to $2048^3$, together with the bottleneck resolution from $64^3$ to $128^3$.
Figure~\ref{fig:suppl_resolution_scaling} compares reconstructions of a large scene captured by a drone. Increasing the output resolution from $1024^3$ to $2048^3$ yields clearer local geometry and better preserves fine details, as highlighted in the enlarged regions. 
This flexibility is particularly useful for large-scale scenes, where the default voxel resolution may be insufficient to resolve small structures. Higher resolutions require additional computation and memory, offering a flexible trade-off between reconstruction quality and computational cost at test time.

\section{Mesh Reconstruction}
\label{sec:suppl_mesh_reconstruction}

\begin{figure*}[t]
    \centering
    \includegraphics[width=\textwidth]{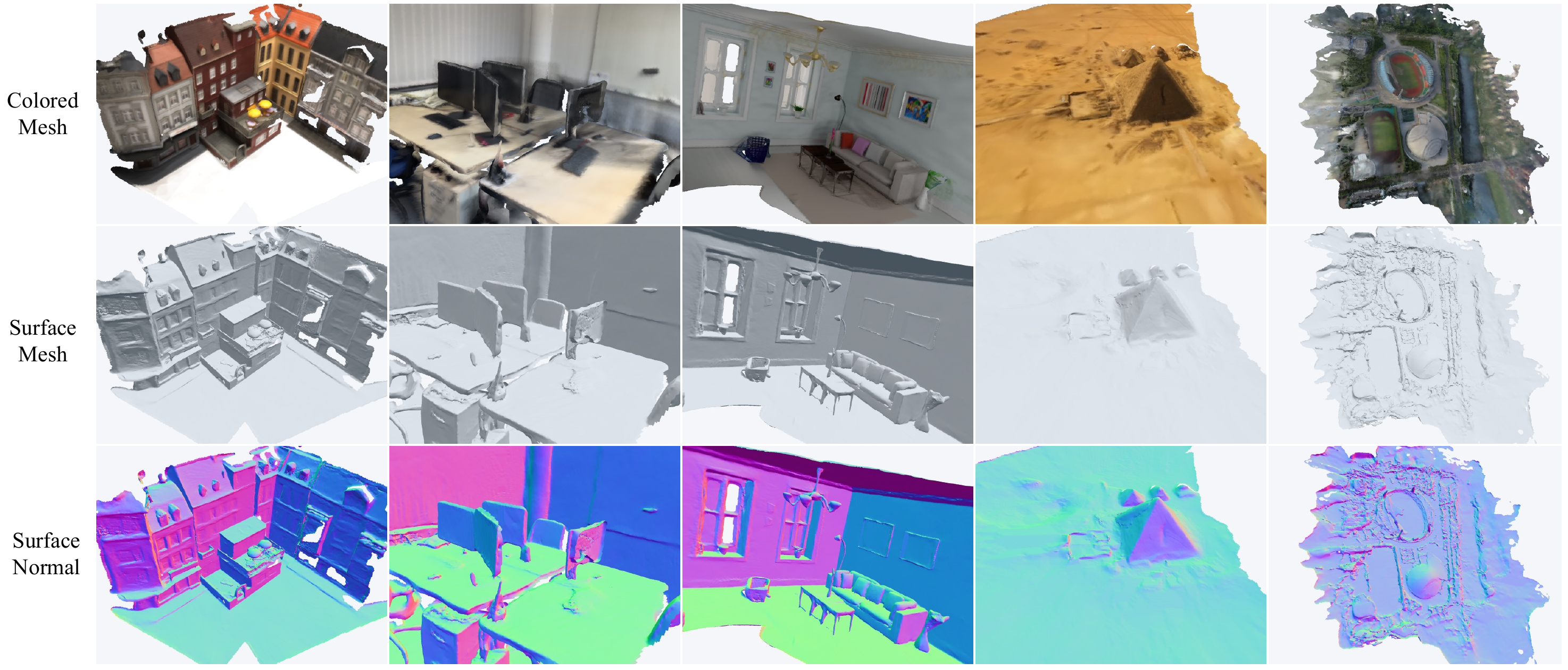}
    \caption{\textbf{Mesh reconstruction from VSurf's oriented points using screened Poisson surface reconstruction.} From top to bottom, we show colored meshes, uncolored surface meshes, and surface normals across diverse scenes.}
    \label{fig:suppl_mesh_reconstruction}
\end{figure*}

The oriented points produced by VSurf can be readily converted into a mesh using screened Poisson surface reconstruction (SPSR)~\cite{kazhdan2013screenedpoisson}.
We evaluate this conversion on N-RGBD~\cite{azinovic2022nrgbd}, applying SPSR at a resolution of 512 to VSurf's predicted points and sampling 100K points from each resulting mesh.
We evaluate these sampled points using the same alignment procedure and metrics as in the main experiments.
Table~\ref{tab:suppl_mesh_reconstruction} compares the mesh-based results with direct point evaluation and the VGGT-$\Omega$ and Surflo baselines.
Mesh reconstruction yields nearly identical results to direct point evaluation: CD remains at 0.35, while F1 decreases by 0.15 percentage points and NC increases by 0.14 percentage points.
These results indicate that SPSR preserves VSurf's reconstruction quality when converting its oriented points into meshes.
Figure~\ref{fig:suppl_mesh_reconstruction} shows qualitative mesh reconstruction results across diverse scenes.

\input{tables/suppl_mesh_reconstruction}

\section{Limitations and Future Works}
\label{sec:suppl_limitations}

\begin{figure}[ht]
    \centering
    \includegraphics[width=0.9\columnwidth]{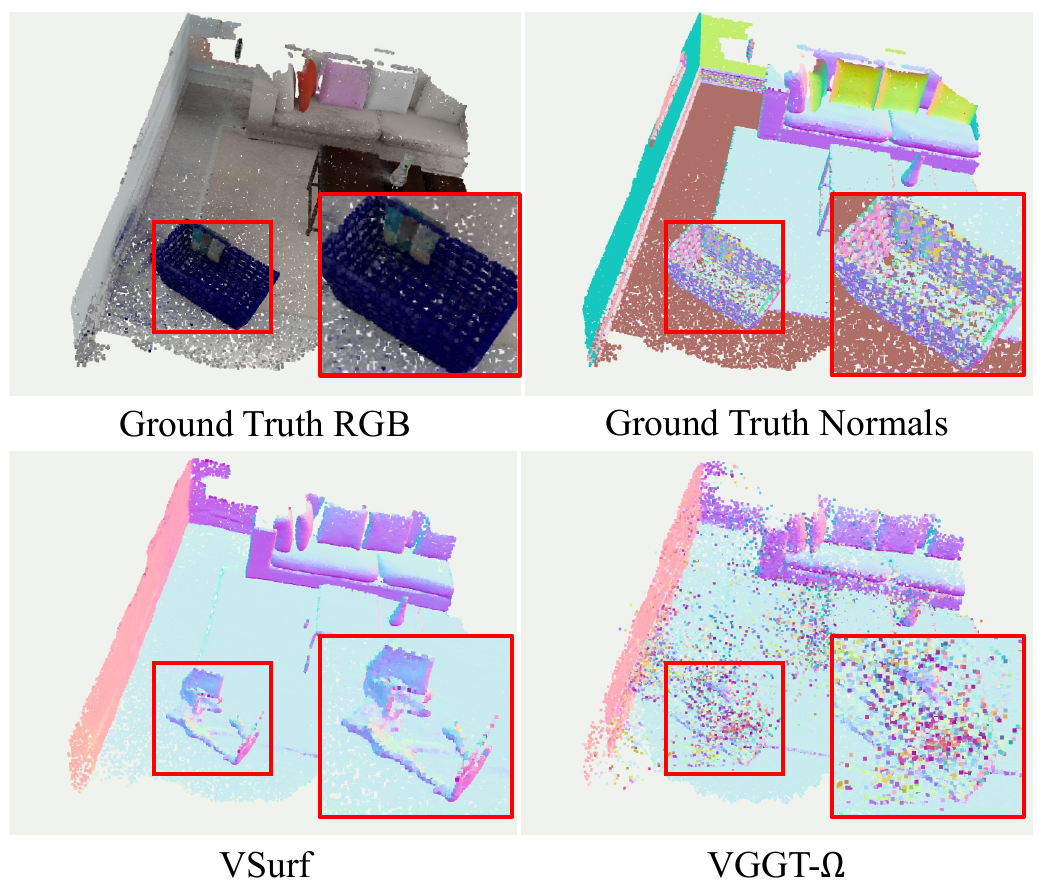}
    \caption{\textbf{Failure case with inaccurate frontend geometry.} Red boxes and enlarged views highlight an object for which VSurf fails to recover the complete surface despite more coherent geometry.}
    \label{fig:suppl_failure_cases}
\end{figure}

\noindent\textbf{Dependence on frontend geometry.}
VSurf uses the pretrained frontend's geometry to construct its initial voxel support and organize image features in 3D. Although the structured scene representation can consolidate noisy predictions, severely inaccurate frontend geometry may place features at incorrect locations or leave insufficient support for the true surface. In such cases, subsequent context fusion and decoding may not recover the correct scene structure.
Figure~\ref{fig:suppl_failure_cases} illustrates this limitation: VSurf produces more coherent surfaces than the frontend, but the highlighted box remains incompletely reconstructed. Future work could incorporate confidence-aware feature fusion and jointly refine the frontend geometry and voxel support to better handle unreliable initial predictions.

\noindent\textbf{Static-scene assumption.}
VSurf aggregates observations into a single scene representation and assumes that the underlying geometry remains static across views. Moving objects can introduce inconsistent geometric evidence, potentially causing duplicated, blurred, or missing surfaces. Extending the representation with temporal information and separating static structure from dynamic components are promising directions for reconstructing scenes with motion.

\noindent\textbf{Fine details in large environments.}
Spatial discretization may limits fine detail for very large scenes, making thin structures and small objects harder to recover.
Test-time resolution scaling alleviates this limitation but increases computation and memory requirements. 
Future work could explore adaptive-resolution decoding and divide-and-conquer strategies to better preserve detail without uniformly increasing memory and computation costs.

%% file: tables/suppl_training_datasets.tex
\begin{table}[ht]
    \centering
    \caption{Training datasets. We report the source, scene type, and number of scenes. Each scene is capped at 500 frames using uniform sampling.}
    \label{tab:suppl_training_datasets}
    \footnotesize
    \setlength{\tabcolsep}{2.5pt}
    \begin{tabular*}{\columnwidth}{@{\extracolsep{\fill}}lccc@{}}
        \toprule
        Dataset & Source & Type & Num. scenes \\
        \midrule
        AriaSyntheticENV~\cite{pan2023aria} & Synthetic & Indoor & 5,000 \\
        ARKitScenes~\cite{baruch2021arkitscenes} & Real & Indoor & 3,344 \\
        BlendedMVS~\cite{yao2020blendedmvs} & Real & Object, Outdoor & 502 \\
        DL3DV~\cite{ling2024dl3dv} & Real & Indoor, Outdoor & 10,412 \\
        Hypersim~\cite{roberts2021hypersim} & Synthetic & Indoor & 456 \\
        MegaSynth~\cite{jiang2025megasynth} & Synthetic & Indoor & 6,720 \\
        MidAir~\cite{fonder2019midair} & Synthetic & Outdoor & 144 \\
        MVS-Synth~\cite{huang2018mvssynth} & Synthetic & Outdoor & 120 \\
        OmniObject3D~\cite{wu2023omniobject3d} & Synthetic & Object & 3,502 \\
        ScanNet~\cite{dai2017scannet} & Real & Indoor & 1,512 \\
        ScanNet++~\cite{yeshwanth2023scannetpp} & Real & Indoor & 886 \\
        SceneNetRGBD~\cite{mccormac2017scenenet} & Synthetic & Indoor & 17,865 \\
        TartanAirV2~\cite{wang2020tartanair} & Synthetic & Indoor, Outdoor & 1,122 \\
        VKitti~\cite{cabon2020virtualkitti} & Synthetic & Outdoor & 50 \\
        WildRGB-D~\cite{xia2024wildrgbd} & Real & Object & 18,797 \\
        \bottomrule
    \end{tabular*}
\end{table}

%% file: tables/suppl_global_attention.tex
\begin{table}[ht]
    \centering
    \caption{Comparison of backbone architectures on N-RGBD~\cite{azinovic2022nrgbd}.}
    \label{tab:suppl_global_attention}
    \footnotesize
    \setlength{\tabcolsep}{2.5pt}
    \begin{tabular*}{\columnwidth}{@{\extracolsep{\fill}}lccccc@{}}
        \toprule
        Architecture & CD$\downarrow$ & F1$\uparrow$ & NC$\uparrow$ & Param (M)$\downarrow$ & Time (s)$\downarrow$ \\
        \midrule
        Fully convolutional & 0.51 & 80.31 & 83.54 & 831 & 4.1 \\
        Windowed attention & 0.40 & 84.84 & 87.13 & \textbf{792} & 3.6 \\
        Global attention (VSurf) & \textbf{0.35} & \textbf{86.52} & \textbf{89.98} & \textbf{792} & \textbf{3.4} \\
        \bottomrule
    \end{tabular*}
\end{table}

%% file: tables/6_input_frames.tex
\begin{table}[t]
    \centering
    \caption{Inference runtime and GPU memory consumption of VSurf and the VGGT-$\Omega$~\cite{wang2026vggtomega} frontend on N-RGBD~\cite{azinovic2022nrgbd} with varying numbers of input views. The metrics of VSurf are measured separately, excluding the VGGT-$\Omega$ frontend.}
    \label{6_input_frames}
    \scriptsize
    \setlength{\tabcolsep}{1.5pt}
    \begin{tabular*}{\columnwidth}{@{\extracolsep{\fill}}llcccccccc@{}}
        \toprule
        Metric & Method & 4 & 8 & 10 & 20 & 50 & 100 & 200 & 300 \\
        \midrule
        \multirow{2}{*}{Time (s)}
        & VSurf
        & 0.10 & 0.14 & 0.16 & 0.25
        & 0.53 & 0.95 & 1.76 & 2.55 \\
        & VGGT-$\Omega$
        & 0.06 & 0.11 & 0.13 & 0.27
        & 0.88 & 2.47 & 7.86 & 16.28 \\
        \midrule
        \multirow{2}{*}{Mem. (GB)}
        & VSurf
        & 4.95 & 5.39 & 5.62 & 6.03
        & 7.42 & 9.13 & 14.96 & 20.83 \\
        & VGGT-$\Omega$
        & 6.63 & 6.87 & 7.00 & 7.61
        & 9.44 & 12.49 & 18.59 & 24.69 \\
        \bottomrule
    \end{tabular*}
\end{table}

%% file: tables/suppl_mesh_reconstruction.tex
\begin{table}[ht]
    \centering
    \caption{Surface reconstruction on N-RGBD. VSurf (Mesh) uses SPSR at a resolution of 512, followed by sampling 100K points for evaluation.}
    \label{tab:suppl_mesh_reconstruction}
    \footnotesize
    \setlength{\tabcolsep}{2.5pt}
    \begin{tabular*}{\columnwidth}{@{\extracolsep{\fill}}lccc@{}}
        \toprule
        Method & CD$\downarrow$ & F1$\uparrow$ & NC$\uparrow$ \\
        \midrule
        VGGT-$\Omega$~\cite{wang2026vggtomega} & 0.44 & 83.28 & 88.65 \\
        Surflo~\cite{guedon2026surflo} & 1.23 & 48.17 & 66.51 \\
        \midrule
        VSurf (Point) & \textbf{0.35} & \textbf{86.52} & 89.98 \\
        VSurf (Mesh) & \textbf{0.35} & 86.37 & \textbf{90.12} \\
        \bottomrule
    \end{tabular*}
\end{table}

%% file: main.bib
@String(CVPR= {IEEE Conf. Comput. Vis. Pattern Recog.})

@String(ICCV= {Int. Conf. Comput. Vis.})

@String(ECCV= {Eur. Conf. Comput. Vis.})

@String(ICLR = {Int. Conf. Learn. Represent.})

@String(CVPRW= {IEEE Conf. Comput. Vis. Pattern Recog. Worksh.})

@String(CVPR  = {CVPR})

@String(ICCV  = {ICCV})

@String(ECCV  = {ECCV})

@String(ICLR  = {ICLR})

@String(CVPRW= {CVPRW})

@inproceedings{wang2025vggt,
  title={Vggt: Visual geometry grounded transformer},
  author={Wang, Jianyuan and Chen, Minghao and Karaev, Nikita and Vedaldi, Andrea and Rupprecht, Christian and Novotny, David},
  booktitle={CVPR},
  year={2025},
}

@article{guedon2026surflo,
  title       = {Surflo: Consistent 3D Surface Flow Model with Global State},
  author      = {Gu{\'e}don, Antoine and Nakamura, Shu and Dufour, Nicolas
                  and Lei, Jiahui and Nishino, Ko and Kanazawa, Angjoo},
  journal     = {NeurIPS},
  year        = {2026}
}

@inproceedings{wang2026vggtomega,
  title     = {{VGGT-$\Omega$}},
  author    = {Jianyuan Wang and Minghao Chen and Shangzhan Zhang and Nikita Karaev and Johannes Sch{\"o}nberger and Patrick Labatut and Piotr Bojanowski and David Novotny and Andrea Vedaldi and Christian Rupprecht},
  booktitle = {CVPR},
  year      = {2026}
}

@inproceedings{yue2026litept,
  title={Litept: Lighter yet stronger point transformer},
  author={Yue, Yuanwen and Robert, Damien and Wang, Jianyuan and Hong, Sunghwan and Wegner, Jan Dirk and Rupprecht, Christian and Schindler, Konrad},
  booktitle={CVPR},
  year={2026}
}

@inproceedings{yilmaz2026volt,
  title={Volume transformer: Revisiting vanilla transformers for 3d scene understanding},
  author={Yilmaz, Kadir and Kruse, Adrian and H{\"o}fer, Tristan and de Geus, Daan and Leibe, Bastian},
  booktitle={ECCV},
  year={2026}
}

@inproceedings{ren2024xcube,
  title={Xcube: Large-scale 3d generative modeling using sparse voxel hierarchies},
  author={Ren, Xuanchi and Huang, Jiahui and Zeng, Xiaohui and Museth, Ken and Fidler, Sanja and Williams, Francis},
  booktitle={CVPR},
  year={2024}
}

@inproceedings{barron2022mipnerf360,
  title={Mip-nerf 360: Unbounded anti-aliased neural radiance fields},
  author={Barron, Jonathan T and Mildenhall, Ben and Verbin, Dor and Srinivasan, Pratul P and Hedman, Peter},
  booktitle={CVPR},
  year={2022}
}

@inproceedings{he2025sparseflex,
  title={Sparseflex: High-resolution and arbitrary-topology 3d shape modeling},
  author={He, Xianglong and Zou, Zi-Xin and Chen, Chia-Hao and Guo, Yuan-Chen and Liang, Ding and Yuan, Chun and Ouyang, Wanli and Cao, Yan-Pei and Li, Yangguang},
  booktitle={ICCV},
  year={2025}
}

@article{depthanything3,
  title={Depth Anything 3: recovering the visual space from any views},
  author={Haotong Lin and Sili Chen and Jun Hao Liew and Donny Y. Chen and Zhenyu Li and Guang Shi and Jiashi Feng and Bingyi Kang},
  journal={arXiv preprint},
  year={2025}
}

@inproceedings{wang2026pi3,
  title={{$\pi^3$}: Permutation-Equivariant Visual Geometry Learning},
  author={Wang, Yifan and Zhou, Jianjun and Zhu, Haoyi and Chang, Wenzheng and Zhou, Yang and Li, Zizun and Chen, Junyi and Pang, Jiangmiao and Shen, Chunhua and He, Tong},
  booktitle={ICLR},
  year={2026}
}

@article{chen2026nova3r,
  title={Nova3r: Non-pixel-aligned visual transformer for amodal 3d reconstruction},
  author={Chen, Weirong and Zheng, Chuanxia and Zhang, Ganlin and Vedaldi, Andrea and Cremers, Daniel},
  journal={ICLR},
  year={2026}
}

@inproceedings{wang2025cut3r,
  title={Continuous 3D Perception Model with Persistent State},
  Author = {Qianqian Wang and Yifei Zhang and Aleksander Holynski and Alexei A. Efros and Angjoo Kanazawa},
  booktitle={CVPR},
  year={2025}
}

@inproceedings{schoenberger2016sfm,
    author={Sch\"{o}nberger, Johannes Lutz and Frahm, Jan-Michael},
    title={Structure-from-Motion Revisited},
    booktitle={CVPR},
    year={2016},
}

@inproceedings{schoenberger2016mvs,
    author={Sch\"{o}nberger, Johannes Lutz and Zheng, Enliang and Pollefeys, Marc and Frahm, Jan-Michael},
    title={Pixelwise View Selection for Unstructured Multi-View Stereo},
    booktitle={ECCV},
    year={2016},
}

@inproceedings{dust3r_cvpr24,
  title={DUSt3R: Geometric 3D Vision Made Easy}, 
  author={Shuzhe Wang and Vincent Leroy and Yohann Cabon and Boris Chidlovskii and Jerome Revaud},
  booktitle = {CVPR},
  year = {2024}
}

@inproceedings{keetha2026mapanything,
  title={Mapanything: Universal feed-forward metric 3d reconstruction},
  author={Keetha, Nikhil and M{\"u}ller, Norman and Sch{\"o}nberger, Johannes and Porzi, Lorenzo and Zhang, Yuchen and Fischer, Tobias and Knapitsch, Arno and Zauss, Duncan and Weber, Ethan and Antunes, Nelson and others},
  booktitle={3DV},
  year={2026}
}

@inproceedings{fang2026dens3r,
  title={Dens3r: A foundation model for 3d geometry prediction},
  author={Fang, Xianze and Gao, Jingnan and Wang, Zhe and Chen, Zhuo and Ren, Xingyu and Lyu, Jiangjing and Ren, Qiao-Mu and Yang, Zhonglei and Yang, Xiaokang and Yan, Yichao and others},
  booktitle={ICLR},
  year={2026}
}

@inproceedings{yang2025fast3r,
  title={Fast3r: Towards 3d reconstruction of 1000+ images in one forward pass},
  author={Yang, Jianing and Sax, Alexander and Liang, Kevin J and Henaff, Mikael and Tang, Hao and Cao, Ang and Chai, Joyce and Meier, Franziska and Feiszli, Matt},
  booktitle={CVPR},
  year={2025}
}

@inproceedings{leroy2024mast3r,
  title={Grounding image matching in 3d with mast3r},
  author={Leroy, Vincent and Cabon, Yohann and Revaud, J{\'e}r{\^o}me},
  booktitle={ECCV},
  year={2024}
}

@inproceedings{wang2025span3r,
  title={3d reconstruction with spatial memory},
  author={Wang, Hengyi and Agapito, Lourdes},
  booktitle={3DV},
  year={2025}
}

@inproceedings{shotton2013sevenscenes,
  title={Scene coordinate regression forests for camera relocalization in RGB-D images},
  author={Shotton, Jamie and Glocker, Ben and Zach, Christopher and Izadi, Shahram and Criminisi, Antonio and Fitzgibbon, Andrew},
  booktitle={CVPR},
  year={2013}
}

@inproceedings{azinovic2022nrgbd,
  title={Neural rgb-d surface reconstruction},
  author={Azinovi{\'c}, Dejan and Martin-Brualla, Ricardo and Goldman, Dan B and Nie{\ss}ner, Matthias and Thies, Justus},
  booktitle={CVPR},
  year={2022},
}

@inproceedings{jensen2014DTU,
  title={Large scale multi-view stereopsis evaluation},
  author={Jensen, Rasmus and Dahl, Anders and Vogiatzis, George and Tola, Engin and Aan{\ae}s, Henrik},
  booktitle={CVPR},
  year={2014}
}

@article{wu2026ivgt,
  title={IVGT: Implicit Visual Geometry Transformer for Neural Scene Representation},
  author={Wu, Yuqi and Hu, Tianyu and Zheng, Wenzhao and Huang, Yuanhui and Sun, Haowen and Zhou, Jie and Lu, Jiwen},
  journal={arXiv preprint},
  year={2026}
}

@inproceedings{curless1996tsdf,
  title={A volumetric method for building complex models from range images},
  author={Curless, Brian and Levoy, Marc},
  booktitle={Proceedings of the 23rd annual conference on Computer graphics and interactive techniques},
  year={1996}
}

@inproceedings{kazhdan2006poisson,
  title={Poisson surface reconstruction},
  author={Kazhdan, Michael and Bolitho, Matthew and Hoppe, Hugues and others},
  booktitle={Proceedings of the fourth Eurographics symposium on Geometry processing},
  year={2006}
}

@article{kazhdan2013screenedpoisson,
  title={Screened poisson surface reconstruction},
  author={Kazhdan, Michael and Hoppe, Hugues},
  journal={ACM Transactions on Graphics},
  volume={32},
  number={3},
  pages={1--13},
  year={2013}
}

@inproceedings{park2019deepsdf,
  title={Deepsdf: Learning continuous signed distance functions for shape representation},
  author={Park, Jeong Joon and Florence, Peter and Straub, Julian and Newcombe, Richard and Lovegrove, Steven},
  booktitle={CVPR},
  year={2019}
}

@article{umeyama1991least,
  title={Least-squares estimation of transformation parameters between two point patterns},
  author={Umeyama, Shinji},
  journal={IEEE Transactions on pattern analysis and machine intelligence},
  volume={13},
  number={4},
  pages={376--380},
  year={1991}
}

@inproceedings{rusinkiewicz2001icp,
  title={Efficient variants of the ICP algorithm},
  author={Rusinkiewicz, Szymon and Levoy, Marc},
  booktitle={Proceedings third international conference on 3-D digital imaging and modeling},
  year={2001}
}

@inproceedings{mescheder2019occupancy,
  title={Occupancy networks: Learning 3d reconstruction in function space},
  author={Mescheder, Lars and Oechsle, Michael and Niemeyer, Michael and Nowozin, Sebastian and Geiger, Andreas},
  booktitle={CVPR},
  year={2019}
}

@article{wang2021neus,
  title={NeuS: Learning Neural Implicit Surfaces by Volume Rendering for Multi-view Reconstruction}, 
  author={Peng Wang and Lingjie Liu and Yuan Liu and Christian Theobalt and Taku Komura and Wenping Wang},
  journal={NeurIPS},
  year={2021}
}

@inproceedings{jiang2020lig,
  title={Local implicit grid representations for 3d scenes},
  author={Jiang, Chiyu and Sud, Avneesh and Makadia, Ameesh and Huang, Jingwei and Nie{\ss}ner, Matthias and Funkhouser, Thomas},
  booktitle={CVPR},
  year={2020}
}

@inproceedings{peng2020convonet,
  title={Convolutional occupancy networks},
  author={Peng, Songyou and Niemeyer, Michael and Mescheder, Lars and Pollefeys, Marc and Geiger, Andreas},
  booktitle={ECCV},
  year={2020}
}

@inproceedings{xiang2025trellis,
  title={Structured 3d latents for scalable and versatile 3d generation},
  author={Xiang, Jianfeng and Lv, Zelong and Xu, Sicheng and Deng, Yu and Wang, Ruicheng and Zhang, Bowen and Chen, Dong and Tong, Xin and Yang, Jiaolong},
  booktitle={CVPR},
  year={2025}
}

@inproceedings{xiang2026trellis2,
  title={Native and compact structured latents for 3d generation},
  author={Xiang, Jianfeng and Chen, Xiaoxue and Xu, Sicheng and Wang, Ruicheng and Lv, Zelong and Deng, Yu and Zhu, Hongyuan and Dong, Yue and Zhao, Hao and Yuan, Nicholas Jing and others},
  booktitle={CVPR},
  year={2026}
}

@article{asim2026scenetok,
  title={Scenetok: A compressed, diffusable token space for 3d scenes},
  author={Asim, Mohammad and Wewer, Christopher and Lenssen, Jan Eric},
  journal={CVPR},
  year={2026}
}

@article{ren2026tokengs,
  title={Tokengs: Decoupling 3d gaussian prediction from pixels with learnable tokens},
  author={Ren, Jiawei and Tyszkiewicz, Michal Jan and Huang, Jiahui and Gojcic, Zan},
  journal={CVPR},
  year={2026}
}

@inproceedings{deng2026vggtlong,
  title={Vggt-long: Chunk it, loop it, align it--pushing vggt’s limits on kilometer-scale long rgb sequences},
  author={Deng, Kai and Ti, Zexin and Xu, Jiawei and Yang, Jian and Xie, Jin},
  booktitle={ICRA},
  year={2026}
}

@article{baruch2021arkitscenes,
  title={Arkitscenes: A diverse real-world dataset for 3d indoor scene understanding using mobile rgb-d data},
  author={Baruch, Gilad and Chen, Zhuoyuan and Dehghan, Afshin and Dimry, Tal and Feigin, Yuri and Fu, Peter and Gebauer, Thomas and Joffe, Brandon and Kurz, Daniel and Schwartz, Arik and others},
  journal={NeurIPS},
  year={2021}
}

@inproceedings{ling2024dl3dv,
  title={Dl3dv-10k: A large-scale scene dataset for deep learning-based 3d vision},
  author={Ling, Lu and Sheng, Yichen and Tu, Zhi and Zhao, Wentian and Xin, Cheng and Wan, Kun and Yu, Lantao and Guo, Qianyu and Yu, Zixun and Lu, Yawen and others},
  booktitle={CVPR},
  year={2024}
}

@inproceedings{pan2023aria,
  title={Aria digital twin: A new benchmark dataset for egocentric 3d machine perception},
  author={Pan, Xiaqing and Charron, Nicholas and Yang, Yongqian and Peters, Scott and Whelan, Thomas and Kong, Chen and Parkhi, Omkar and Newcombe, Richard and Ren, Yuheng Carl},
  booktitle={ICCV},
  year={2023}
}

@inproceedings{roberts2021hypersim,
  title={Hypersim: A photorealistic synthetic dataset for holistic indoor scene understanding},
  author={Roberts, Mike and Ramapuram, Jason and Ranjan, Anurag and Kumar, Atulit and Bautista, Miguel Angel and Paczan, Nathan and Webb, Russ and Susskind, Joshua M},
  booktitle={ICCV},
  year={2021}
}

@inproceedings{jiang2025megasynth,
  title={Megasynth: Scaling up 3d scene reconstruction with synthesized data},
  author={Jiang, Hanwen and Xu, Zexiang and Xie, Desai and Chen, Ziwen and Jin, Haian and Luan, Fujun and Shu, Zhixin and Zhang, Kai and Bi, Sai and Sun, Xin and others},
  booktitle={CVPR},
  year={2025}
}

@inproceedings{huang2018mvssynth,
  title={Deepmvs: Learning multi-view stereopsis},
  author={Huang, Po-Han and Matzen, Kevin and Kopf, Johannes and Ahuja, Narendra and Huang, Jia-Bin},
  booktitle={CVPR},
  year={2018},
}

@inproceedings{wu2023omniobject3d,
  title={Omniobject3d: Large-vocabulary 3d object dataset for realistic perception, reconstruction and generation},
  author={Wu, Tong and Zhang, Jiarui and Fu, Xiao and Wang, Yuxin and Ren, Jiawei and Pan, Liang and Wu, Wayne and Yang, Lei and Wang, Jiaqi and Qian, Chen and others},
  booktitle={CVPR},
  year={2023}
}

@inproceedings{dai2017scannet,
  title={Scannet: Richly-annotated 3d reconstructions of indoor scenes},
  author={Dai, Angela and Chang, Angel X and Savva, Manolis and Halber, Maciej and Funkhouser, Thomas and Nie{\ss}ner, Matthias},
  booktitle={CVPR},
  year={2017}
}

@inproceedings{yeshwanth2023scannetpp,
  title={Scannet++: A high-fidelity dataset of 3d indoor scenes},
  author={Yeshwanth, Chandan and Liu, Yueh-Cheng and Nie{\ss}ner, Matthias and Dai, Angela},
  booktitle={ICCV},
  year={2023}
}

@inproceedings{mccormac2017scenenet,
  title={SceneNet RGB-D: Can 5M synthetic images beat generic ImageNet pre-training on indoor segmentation?},
  author={McCormac, John and Handa, Ankur and Leutenegger, Stefan and Davison, Andrew J},
  booktitle={ICCV},
  year={2017}
}

@inproceedings{wang2020tartanair,
  title={Tartanair: A dataset to push the limits of visual slam},
  author={Wang, Wenshan and Zhu, Delong and Wang, Xiangwei and Hu, Yaoyu and Qiu, Yuheng and Wang, Chen and Hu, Yafei and Kapoor, Ashish and Scherer, Sebastian},
  booktitle={IROS},
  year={2020}
}

@inproceedings{yao2020blendedmvs,
  title={Blendedmvs: A large-scale dataset for generalized multi-view stereo networks},
  author={Yao, Yao and Luo, Zixin and Li, Shiwei and Zhang, Jingyang and Ren, Yufan and Zhou, Lei and Fang, Tian and Quan, Long},
  booktitle={CVPR},
  year={2020}
}

@article{cabon2020virtualkitti,
  title={Virtual kitti 2},
  author={Cabon, Yohann and Murray, Naila and Humenberger, Martin},
  journal={arXiv preprint},
  year={2020}
}

@inproceedings{fonder2019midair,
  title={Mid-air: A multi-modal dataset for extremely low altitude drone flights},
  author={Fonder, Michael and Van Droogenbroeck, Marc},
  booktitle={CVPRW},
  year={2019}
}

@inproceedings{xia2024wildrgbd,
  title={Rgbd objects in the wild: Scaling real-world 3d object learning from rgb-d videos},
  author={Xia, Hongchi and Fu, Yang and Liu, Sifei and Wang, Xiaolong},
  booktitle={CVPR},
  year={2024}
}

@inproceedings{wang2026flashvggt,
  title={Flashvggt: Efficient and scalable visual geometry transformers with compressed descriptor attention},
  author={Wang, Zipeng and Xu, Dan},
  booktitle={CVPR},
  year={2026}
}

@article{wang2026hyrf,
  title={Hyrf: Hybrid radiance fields for memory-efficient and high-quality novel view synthesis},
  author={Wang, Zipeng and Xu, Dan},
  journal={NeurIPS},
  year={2025}
}

@article{wu2026point3r,
  title={Point3r: Streaming 3d reconstruction with explicit spatial pointer memory},
  author={Wu, Yuqi and Zheng, Wenzhao and Zhou, Jie and Lu, Jiwen},
  journal={NeurIPS},
  year={2026}
}

@inproceedings{wu2024ptv3,
  title={Point transformer v3: Simpler, faster, stronger},
  author={Wu, Xiaoyang and Jiang, Li and Wang, Peng-Shuai and Liu, Zhijian and Liu, Xihui and Qiao, Yu and Ouyang, Wanli and He, Tong and Zhao, Hengshuang},
  booktitle={2024 IEEE/CVF Conference on Computer Vision and Pattern Recognition (CVPR)},
  pages={4840--4851},
  year={2024},
  organization={IEEE}
}
